%% file: sigconf.tex
\documentclass[sigconf]{acmart}
\AtBeginDocument{%
  }

\copyrightyear{2027}
\acmYear{2027}
\setcopyright{cc}
\setcctype{by}
\acmConference[KDD 2027] {Proceedings of the 33rd ACM SIGKDD Conference on Knowledge Discovery and Data Mining V.1}{August 1--5, 2027}{San Jose, CA, USA.}
\acmBooktitle{Proceedings of the 33rd ACM SIGKDD Conference on Knowledge Discovery and Data Mining V.1 (KDD 2027), August 1--5, 2027, San Jose, CA, USA}
\acmISBN{979-8-4007-3134-1/2027/08}
\acmDOI{10.1145/3862868.3871623}
\usepackage{xspace}
\newcommand{\model}{BRIDGE-CH4\xspace}
\usepackage{subcaption}
\usepackage{multirow}
\usepackage{balance}

\newcommand{\squishlist}{
    \begin{list}{$\bullet$}
        { \setlength{\itemsep}{0pt}      \setlength{\parsep}{0pt}
            \setlength{\topsep}{0.5pt}       \setlength{\partopsep}{0pt}
            \setlength{\listparindent}{-2pt}
            \setlength{\itemindent}{-5pt}
            \setlength{\leftmargin}{0.5em} \setlength{\labelwidth}{0em}
            \setlength{\labelsep}{0.2em} } }
    
\newcommand{\squishend}{
\end{list}  }

\begin{document}

\title{From Coarse Grids to Sparse Chambers: Simulation–Observation Integrated Learning for Global Methane Uptake Prediction}

\author{Rongchao Dong}
\affiliation{%
  \institution{Rutgers University}
  \city{New Brunswick}
  \state{NJ}
  \country{USA}
}
\email{rongchao.dong@rutgers.edu}

\author{Yiming Sun}
\affiliation{%
  \institution{Rutgers University}
  \city{New Brunswick}
  \state{NJ}
  \country{USA}
  }
\email{yiming.sun99@rutgers.edu}

\author{Chonghao Qiu}
\affiliation{%
  \institution{Rutgers University}
  \city{New Brunswick}
  \state{NJ}
  \country{USA}
  }
\email{cq129@rutgers.edu}

\author{Shuo Chen}
\affiliation{%
  \institution{Purdue University}
  \city{West Lafayette}
  \state{IN}
  \country{USA}
}
\email{chen4371@purdue.edu}

\author{Youmi Oh}

\affiliation{%
  \institution{University of Colorado Boulder}
  \city{Boulder}
  \state{CO}
  \country{USA}
}

\affiliation{%
  \institution{National Oceanic and Atmospheric Administration (NOAA)}
  \city{Boulder}
  \state{CO}
  \country{USA}
}
\email{youmi.oh@noaa.gov}

\author{Licheng Liu}
\affiliation{%
  \institution{University of Wisconsin–Madison}
  \city{Madison}
  \state{WI}
  \country{USA}
  }
\email{licheng.liu@wisc.edu}

\author{Yiqun Xie}
\affiliation{
    \institution{University of Maryland, College Park}
    \city{College Park}
    \state{MD}
    \country{USA}
}
\email{xie@umd.edu}

\author{Xiaowei Jia}
\correspondingauthor
\affiliation{%
  \institution{Rutgers University}
  \city{New Brunswick}
  \state{NJ}
  \country{USA}
}
\email{xj159@cs.rutgers.edu}

\renewcommand{\shortauthors}{Rongchao Dong et al.}
\begin{abstract}
Methane ($\mathrm{CH}_4$) uptake is a major component of the natural methane cycle, yet remains highly uncertain due to complex biogeochemical controls and heterogeneous data sources.
Process-based models provide spatially complete but coarse-grained simulations, which can be biased by simplifying biogeochemical assumptions and spatially averaged inputs.
In contrast, square-meter-scale chamber measurements directly observe methane uptake, 
but are sparse and irregularly distributed worldwide. 
Machine learning approaches have been adopted 
to connect these sources by pretraining on simulations and fine-tuning on observations.
However, simulation biases and mismatches in spatial resolution, uptake magnitude, and temporal patterns limit the transfer of pretrained simulation-derived knowledge to observation-level prediction.
To address these challenges, we propose \model, a novel \emph{neural process} framework for joint simulation–observation training in global methane uptake prediction.
\model treats gridded simulations as a global context and chamber observations as sparse off-grid evidence, bridging them through a shared latent grid.
Specifically, it initializes the grid from simulations, absorbs chamber observations into the grid through cross-attention, updates temporal states by a neural ODE, propagates chamber-informed information with scalable self-attention, and finally decodes methane uptake predictions on the grid with temperature-constrained latent embedding consistency.
Experiments on temporal and spatial extrapolation show that \model outperforms state-of-the-art baselines,
reducing temporal RMSE by 10.5\% and improving $R^2$ from 0.38 to 0.51.

\end{abstract}





\maketitle

\input{source-files/intro}

\input{source-files/background}
\input{source-files/design}
\input{source-files/experiment}
\input{source-files/related_work}
\input{source-files/conclusion}
\begin{acks}
Rongchao Dong and Xiaowei Jia were partially supported by the National Science Foundation (NSF) grants 2646270, 2644115, 2706324, 2706726, and 2644117, and the NASA grants 80NSSC24K1061 and 80NSSC25K0013.
Youmi Oh and Licheng Liu were supported by the U.S. Department of Energy grant DE-SC0024360.
We also sincerely thank all reviewers for their valuable comments and feedback.
\end{acks}

\bibliographystyle{ACM-Reference-Format}
\balance
\bibliography{source-files/ref}

\appendix
\input{source-files/appendix}

\end{document}

%% file: source-files/intro.tex
\section{Introduction}
Methane is the second most important greenhouse gas, and soil uptake represents the largest biological sink in the global methane cycle~\cite{oh2026revising}.
Accurately estimating methane consumption is essential for understanding the global methane budget and further informing climate mitigation strategies~\cite{budget1,budget2,budget3}.
However, global soil methane uptake remains highly uncertain because it is controlled by complex interactions among climate, soil properties, vegetation, microbial activity, and land-surface conditions~\cite{uncertainty}. 
These controls vary substantially across space and time, making it difficult to extrapolate local measurements to global scales.

\begin{figure}[!t]
    \centering
    \includegraphics[width=0.85\linewidth]{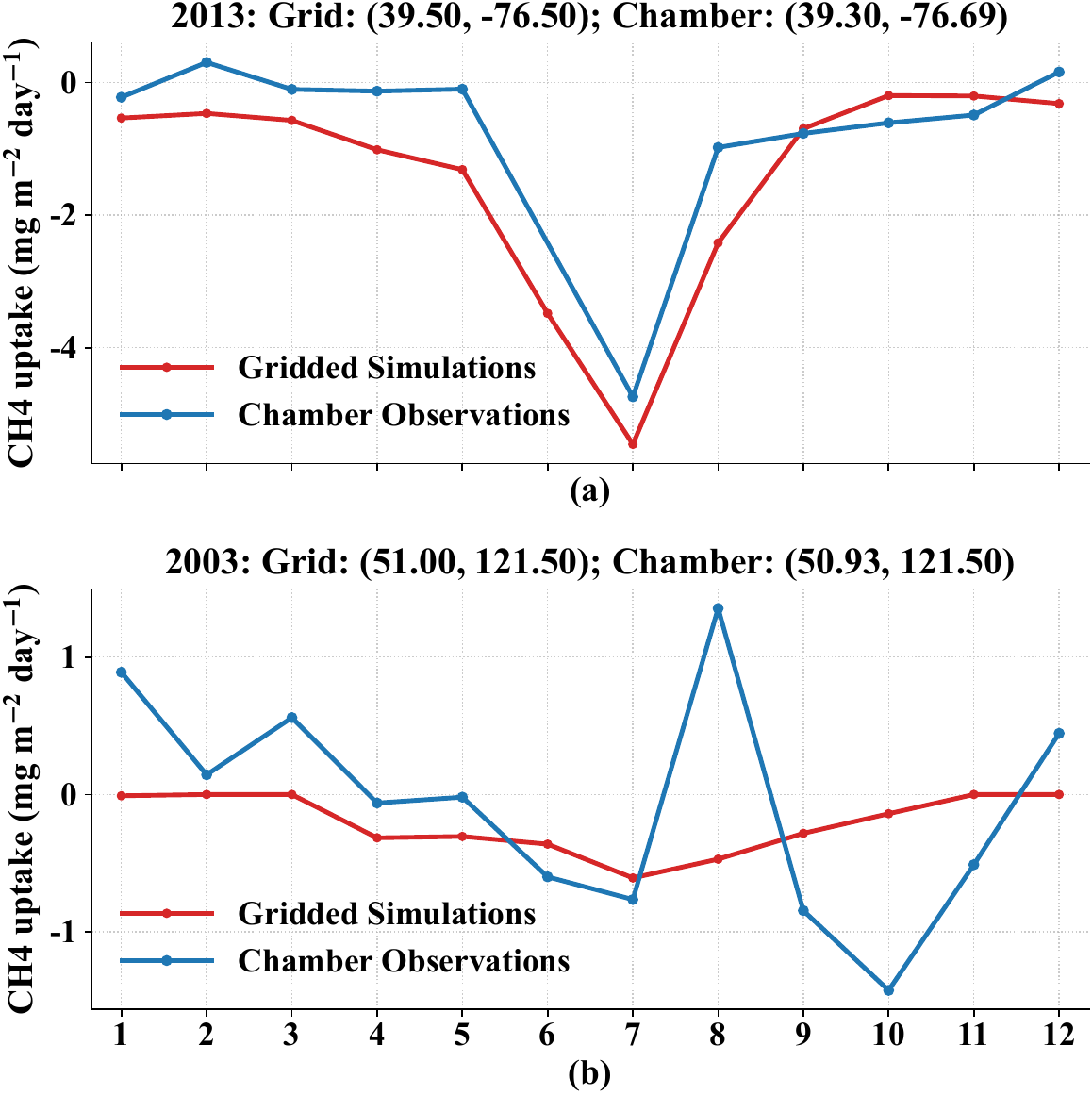}
    \caption{TEM and chamber differences.}
    \label{fig:data_sources}
\end{figure}

Current estimates of soil methane uptake primarily rely on two types of data sources. 
Process-based biogeochemical models~\cite{tem,memo1,memo2} provide spatially complete gridded simulations over long time periods and can be applied globally. 
However, these models are built on limited theoretical understanding of methane dynamics and often require computationally intensive simulations.
To manage modeling uncertainty and reduce computational cost, process-based models typically produce outputs at relatively coarse spatial resolutions (e.g., $0.5/1.0^\circ$ per grid cell), which can oversimplify spatial patterns when using averaged inputs over the coarse grid and introduce systematic biases into the simulated predictions.
In contrast, square-meter-scale chamber measurements~\cite{chamber} provide direct observations of methane consumption at local sites and serve as ground-truth measurements of actual ecosystem behavior.
These observations are more closely tied to local ecosystems, e.g., site-specific soil properties and local temperature dynamics within one square meter, which may differ significantly from the coarse-grained environmental drivers and capture only snapshots of methane uptake.
Consequently, even within the same grid cell, chamber observations may differ substantially from process-based simulations in both temporal patterns and flux magnitudes, as shown in Figure~\ref{fig:data_sources} (b). 
Moreover, chamber measurements are sparse, irregularly distributed, and often limited in temporal coverage due to data collection difficulty and chamber maintenance.


Existing machine learning approaches typically bridge process-based simulations and observed environmental data through pretrain-finetune pipeline~\cite{pretrain}, input augmentation~\cite{input_augmentation}, and domain adaptation~\cite{domain_adaptation1,domain_adaptation2}.
However, none of these approaches explicitly handle both the \textit{spatial-resolution mismatch} between coarse grid-cell averages and point-scale chamber measurements and \textit{distributional mismatch} caused by simulation approximations.
These mismatches may lead to substantial prediction discrepancies in both flux magnitudes and temporal dynamics. 
As a result, 
many existing models could either remain dominated by simulation-derived patterns or overfit to sparse chamber observations~\cite{sun2026x}. 
Additionally, because only a small subset of grid cells directly receives supervision from available chamber measurements, 
the information learned from these observations may not propagate consistently to neighboring regions, resulting in spatially inconsistent predictions and increased uncertainty when extrapolating to unobserved areas. 

To address these challenges, we propose \model, a novel neural-process-based framework that jointly learns from process-based simulations and chamber observations for global methane uptake prediction. 
Neural processes provide a natural formulation for this problem because they model a conditional distribution over target predictions given a set of context observations~\cite{NP}. 
In our problem, 
the gridded simulations provide global contextual information, while the chamber measurements serve as additional local observational context. Conditioned on both sources of information, \model aims to predict at other unmonitored locations. 
This formulation enables \model to jointly exploit the broad spatial coverage of simulations and the local accuracy of observations.

\model adopts a Transformer-based encoder-decoder architecture (Figure~\ref{fig:model_overview}). 
The encoder first constructs a compact latent grid that serves as a shared representation space for the two data sources. 
Process-based simulations initialize the latent grid with global background information, while sparse chamber observations are then injected through cross-attention, allowing each observation to update its most relevant nearby latent grid representations. 
A neural ordinary differential equation (ODE)~\cite{ode} then updates the temporal evolution of each latent grid cell, and
a top-$k$ spatial self-attention is applied over the latent grid to propagate these observational corrections across spatially related regions. 
During decoding, each target site attends to its nearest latent representatives by cross-attention, enabling prediction at arbitrary locations.

To further encourage physical consistency, we introduce a process-informed inductive bias motivated by the $\mathbf{Q}_{10}$ principle~\cite{q10_1}, which characterizes the temperature sensitivity of ecosystem reaction rates. 
Directly imposing a fixed temperature-uptake relationship is inappropriate because methane uptake is governed by multiple interacting biogeochemical processes, with temperature sensitivity varying across ecosystems. 
We therefore regularize the latent representations, where temperature and other environmental controls are integrated, promoting a smooth and consistent response to temperature perturbations while preserving the flexibility of the prediction head.
Finally, a heteroscedastic likelihood yields probabilistic predictions, allowing the model to better accommodate varying levels of noise inherent in methane uptake measurements.  

The experimental results demonstrate that \model consistently provides stronger predictive performance than a diverse set of baselines across multiple spatiotemporal evaluation settings. More broadly, integrating spatially continuous process-based simulations with sparse point observations is a common challenge across environmental science tasks. The proposed framework may therefore be applicable to other geoscientific problems, such as global CO$_2$ flux prediction, where dense CO$_2$ simulations and limited flux tower measurements also provide complementary information.



%% file: source-files/background.tex
\section{Background}
\label{sec:background}

\subsection{Process-Based Simulations}
\label{sec:tem}
Process-based models estimate methane fluxes by formulating the underlying physical, chemical, and biological processes that regulate methanogenesis and methanotrophy within ecosystems. 
In this paper, we use the Terrestrial Ecosystem Model (TEM)~\cite{tem}, a dedicated process-based model designed to simulate methane dynamics across terrestrial ecosystems.
Compared with other simulated data sources (e.g., MeMo~\cite{memo2}), TEM offers longer temporal coverage, finer spatial resolution, and a more comprehensive representation of biogeochemical processes.

Specifically, TEM integrates a hydrological model, a soil thermal model, a carbon/nitrogen dynamics model, and a methane dynamics model. 
These components are driven by environmental variables such as temperature, precipitation, vegetation, and soil characteristics. 
The environmental drivers are first preprocessed into the required format and spatial/temporal resolution. 
TEM executes these components as a sequential pipeline, with each component applying predefined process equations and parameterizations and passing its outputs to subsequent components.
The pipeline finally estimates methane uptake at each target location. 

Process-based simulations are particularly valuable for global methane estimation because they generate spatially and temporally continuous methane uptake estimates across all grid cells and time steps, providing broad spatiotemporal coverage even where direct measurements are unavailable. 
They also encode existing scientific understanding of methane-related ecosystem processes and enable systematic examination of methane uptake responses to environmental changes. 
However, the global coverage of TEM comes at the cost of spatial detail. Due to the substantial computational cost and the limited resolution of the input drivers, TEM outputs are typically generated on coarse grids, such as $0.5^\circ$ grid cells, with each prediction representing an aggregated response over a large and potentially heterogeneous area. 
In addition, its predictions could also be affected by 
limited process assumptions and uncertain parameters
used in the model. 
Consequently, simulated methane uptake may exhibit overly smooth temporal patterns and fail to capture fine-scale local methane dynamics.  
Figure~\ref{fig:data_sources} shows examples of TEM-predicted time series for selected grid cells with chamber observations collected within the same cells, illustrating the temporal dynamics simulated by the model and the ground truth observations.
The geographic coordinates of the grid cells and chamber sites are provided in decimal degrees in (\texttt{latitude}, \texttt{longitude}) format.
As we can see, Figure~\ref{fig:data_sources} (a) shows close alignment between TEM simulations and chamber measurements.
In contrast, Figure~\ref{fig:data_sources} (b) shows substantial differences in both temporal patterns and flux magnitudes, particularly given the generally small magnitude of methane uptake.
\subsection{Chamber Measurements}
Chamber-based measurements provide a direct approach for quantifying methane exchange between the soil surface and the atmosphere and serve as an important ground truth data source~\cite{chamber}.
During measurement, a chamber is placed over a small area of the soil surface, typically covering less than one square meter, and changes in methane concentration within the chamber are monitored over a predefined period, such as a few minutes.
Methane flux is then estimated from the rate of concentration change together with the chamber volume and covered surface area. 
Because both methane-producing and methane-oxidizing microorganisms occur in soils, based on the direction of the concentration change, chamber measurements can capture both methane emissions and consumption. 
As shown in Figure~\ref{fig:data_sources}, positive flux values indicate observed emissions in the corresponding months, whereas negative values indicate uptake. 
In this paper, we focus on upland ecosystems, which account for a major share of soil methane uptake.

Compared with process-based simulations, chamber measurements are collected at a much finer spatial scale and represent only snapshots of methane uptake for a few minutes.
They therefore capture the local ecosystem conditions, including fine-scale variations in soil properties, vegetation, and temperature that may not be represented by coarse gridded drivers. 
However, due to the difficulty of chamber installation, labor-intensive collection, and quality assurance and quality control (QA/QC) processing, 
available chamber sites are sparse, geographically distributed unevenly, and sampled over limited or irregular time periods. 
Therefore, chamber observations alone are insufficient for constructing spatially complete global methane uptake estimates.

Overall, process-based simulations and chamber observations provide complementary information. The former offers broad spatial and temporal coverage but may exhibit systematic biases and limited local detail, whereas the latter provides accurate local constraints but remains sparse in space and time. Integrating these complementary data sources is challenging because of their substantial differences in spatial scale, temporal coverage, and data distributions, which requires a new joint learning framework that combines the global structure provided by process-based simulations with the local fine-scale patterns from chamber observations.

%% file: source-files/design.tex
\section{Problem Formulation}
\label{sec:problem}


Let $
\mathcal{D}_{\mathrm{sim}}
=
\left\{
\left(
\mathbf{s}_{\mathrm{sim}}^{i},
\mathbf{X}_{\mathrm{sim}}^{i},
\mathbf{Y}_{\mathrm{sim}}^{i}
\right)
\right\}_{i=1}^{N_{\mathrm{sim}}}
$
denote the simulation data of one year. 
Here, $\mathbf{s}_\mathrm{sim}^{i} \in \mathbb{R}^{3}$ denotes the recorded timestamp and spatial locations (e.g., latitude and longitude) of simulation grid cell $i$.
$
\mathbf{X}_\mathrm{sim}^{i}
=
\left[
\mathbf{x}_\mathrm{sim}^{i,1},
\ldots,
\mathbf{x}_\mathrm{sim}^{i,T}
\right]
\in \mathbb{R}^{T \times D}$ represents the input drivers, where $T$ is the sequence length and $D$ denotes the number of environmental drivers, and
$
\mathbf{Y}_\mathrm{sim}^{i}
=
\left[
y_\mathrm{sim}^{i,1},
\ldots,
y_\mathrm{sim}^{i,T}
\right]
\in \mathbb{R}^{T}
$
is the corresponding simulated methane uptake sequence. $N_\mathrm{sim}$ is the number of simulation grid cells in the year. We use monthly data and partition the continuous simulation into yearly sequences, with each sequence consisting of $T$=12 monthly time steps.

Similarly, the chamber observation data are denoted by
$
\mathcal{D}_{\mathrm{obs}}
=
\left\{
\left(
\mathbf{s}_{\mathrm{obs}}^{j},
\mathbf{X}_{\mathrm{obs}}^j,
\mathbf{Y}_{\mathrm{obs}}^j
\right)
\right\}_{j=1}^{N_{\mathrm{obs}}},
$
where $\mathbf{s}_{\mathrm{obs}}^j \in \mathbb{R}^{3}$ is the timestamp and location information of the chamber site $j$, $\mathbf{X}_{\mathrm{obs}}^j \in \mathbb{R}^{T \times D}$ and $\mathbf{Y}_{\mathrm{obs}}^j \in \mathbb{R}^{T}$ are the corresponding environmental-driver inputs and the measured methane uptake sequence. 
Note that, due to the difficulty of chamber data collection and subsequent data QA/QC, some monthly observations may be missing from a chamber sequence $\mathbf{Y}_{\mathrm{obs}}^j$. 
We encode these missing values as NaN and apply a validity mask to exclude them from loss computation while preserving a fixed sequence length across all samples.
\subsection{Neural Process Formulation}

Neural processes learn a conditional distribution over target outputs given a set of observed (i.e., labeled) context data samples~\cite{NP}. 
This formulation naturally aligns with our objective of generalizing information from available process-based simulations and chamber observations to unseen locations and time periods.

In particular, we adopt a meta-learning-style training pipeline, where a subset of chamber observations in the training set are used as the context (also known as the support set) for the encoding process, and the remaining training chamber data are used as the validation set for loss computation, which are denoted as: 
\[
\mathcal{C}_{\mathrm{obs}}
=
\left\{
\left(
\mathbf{s}_{\mathrm{obs}}^j,
\mathbf{X}_{\mathrm{obs}}^j,
\mathbf{Y}_{\mathrm{obs}}^j
\right)
\right\}_{j \in \mathcal{I}_{C}},
\]
\[
\mathcal{V}_{\mathrm{obs}}
=
\left\{
\left(
\mathbf{s}_{\mathrm{obs}}^k,
\mathbf{X}_{\mathrm{obs}}^k,
\mathbf{Y}_{\mathrm{obs}}^k
\right)
\right\}_{k \in \mathcal{I}_{V}},
\]
where $\mathcal{I}_{C} \cap \mathcal{I}_{V} = \emptyset$. 

Given the process-based simulation data $\mathcal{D}_{\mathrm{sim}}$, the chamber context $\mathcal{C}_{\mathrm{obs}}$, and the input information of a target chamber site
$
\mathbf{Q}_k
=
\left(
\mathbf{s}_{\mathrm{obs}}^k,
\mathbf{X}_{\mathrm{obs}}^k
\right)
\in \mathcal{V}_{\mathrm{obs}},
$
our objective is to predict the complete methane uptake sequence at the target chamber site:
\[
\widehat{\mathbf{Y}}_{\mathrm{obs}}^k
=
f_{\theta}
\left(
\mathbf{Q}_k;
\mathcal{D}_{\mathrm{sim}},
\mathcal{C}_{\mathrm{obs}}
\right)
\in \mathbb{R}^{T},
\]
where $f_{\theta}$ denotes the model parameterized by $\theta$.
The final prediction objective is supervised by chamber measurements $y_{\mathrm{obs}}^{k}$ with an optional validity mask.
Different subsets of chamber observations are sampled as context and validation for each training iteration. 
This sampling procedure exposes the model to varying amounts and spatial configurations of observational information, enabling it to generalize and make stable predictions under sparse and irregular chamber coverage.

In this formulation, process-based simulations provide auxiliary global context but are not treated as ground-truth labels for the final chamber-level prediction. 
The objective is therefore to retain the broad spatial and temporal information provided by simulations while aligning the predicted sequences with actual chamber observations.
\section{Model Design}
\label{sec:model}

\subsection{Model Overview}
\label{sec:model_overview}

\begin{figure}[!t]
    \centering
    \includegraphics[width=\linewidth]{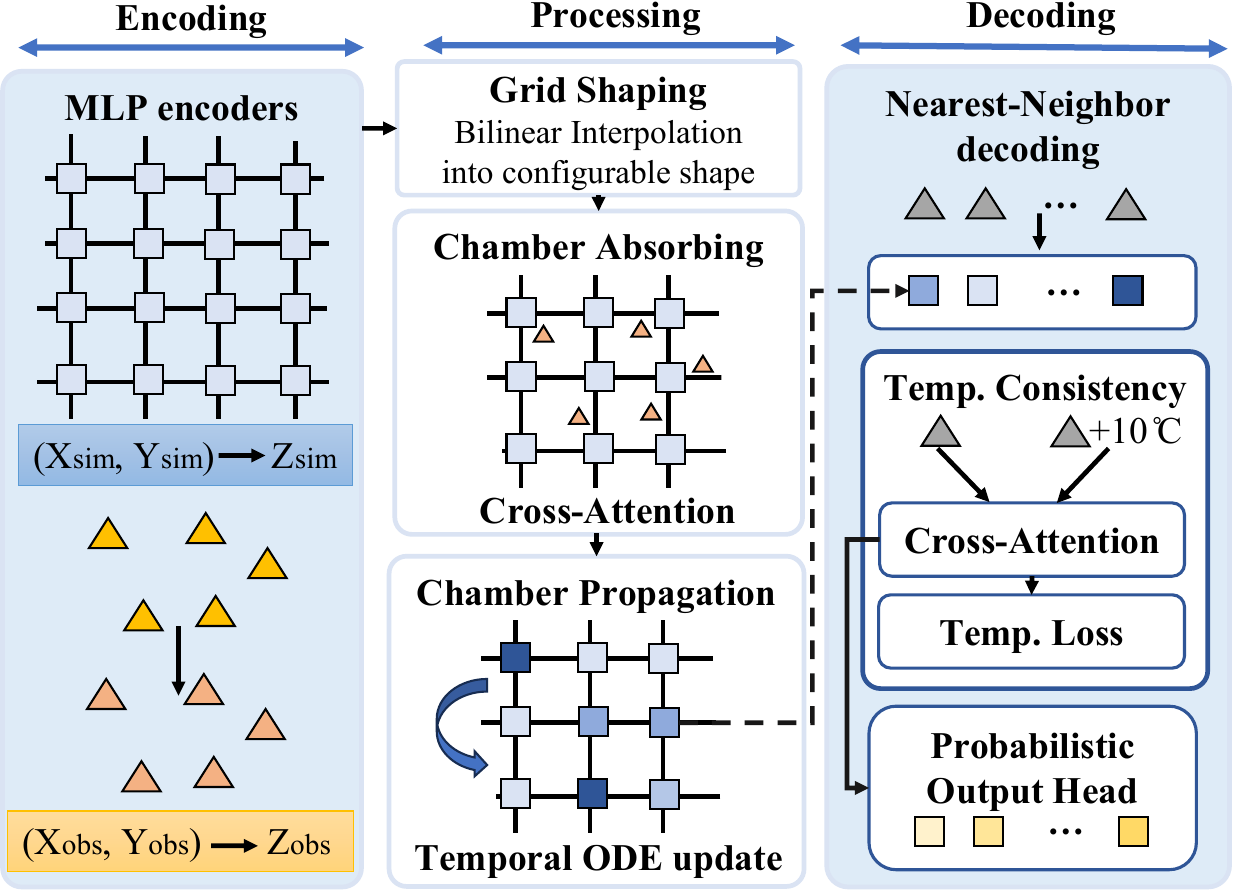}
    \caption{\model architecture overview.}
    \label{fig:model_overview}
\end{figure}

Figure~\ref{fig:model_overview} presents an overview of \model, which consists of three main stages of neural processes: encoding, processing, and target decoding.
In the encoding phase, 
we use separate encoders to embed 
geographic coordinates $\mathbf{s}$, environmental drivers, and target variables (simulated $\mathbf{Y}_{\mathrm{sim}}$ or observed $\mathbf{Y}_{\mathrm{obs}}$) 
from both data sources into a common latent space. 
In the processing phase, the encoded simulation grid is first reshaped into a compact and configurable-size 
\textbf{shared latent grid} through bilinear interpolation. 
The resulting grid preserves the broad spatial structure provided by the process-based simulation while substantially reducing the number of grid cells. 
Chamber observations are then absorbed into 
local grid regions through cross-attention, allowing the shared latent grid to serve as a \emph{bridge} between the two data sources. 
To further propagate the information to unobserved locations and time periods, we introduce an ordinary differential equation (ODE)-based~\cite{ode} temporal evolution module and a top-k spatial self-attention mechanism.
During decoding, for an arbitrary target site, 
it attends to its $k$ nearest latent grid representations, which is then decoded to produce the final methane uptake prediction. 
Inspired by the Q10 principle~\cite{q10_1}, we further construct a counterfactual sample by increasing the temperature by $10^\circ$C and impose a temperature-inspired consistency in the latent embedding space. 

\subsection{Stage 1: Input Encoding}
\label{sec:input_encoding}
For month $t$, we first encode the grid/site information, input features, and methane values separately using separate MLPs.
The resulting embeddings are then concatenated and projected through the corresponding fusion MLP to obtain the final latent representation $\mathbf{Z}$.
For simulations and chamber observations, we have:
\begin{equation}
\begin{aligned}
    \mathbf{Z}_\mathrm{sim}
    &=
    \phi^{g}_{xy}
    \left(
        \left[
        \phi_{s}(\mathbf{s}_\mathrm{sim});
        \phi_x(\mathbf{X}_\mathrm{sim});
        \phi^{g}_y(\mathbf{Y}_\mathrm{sim})
        \right]
    \right),\\
    \mathbf{Z}_{\mathrm{obs}}
    &=
    \phi^{o}_{xy}
    \left(
        \left[
        \phi_{s}(\mathbf{s}_\mathrm{obs});
        \phi_x(\mathbf{X}_{\mathrm{obs}});
        \phi^{o}_y(\mathbf{Y}_{\mathrm{obs}})
        \right]
    \right),
    \end{aligned}
        \label{eq:sim_enc}
\end{equation}
where $\phi_s$ applies Fourier feature encoding~\cite{np2} to the linearly indexed timestamps (e.g., an index of 100 corresponding to 1979-01) and spherical coordinate encoding to the geographic locations~\cite{location_encoding}.
These high-dimensional representations reduce the model's sensitivity to artificial numerical encodings and improve its generalization across space and time.
$\phi_x$ then encodes the environmental drivers, while $\phi_y^g$ and $\phi_y^o$ encode the corresponding simulation and chamber methane values.
$\phi^{g}_{xy}$ and $\phi^{o}_{xy}$ project the corresponding fused embeddings into the final gridded and observational latent representations, respectively.
The encoded representations from both data sources share the same hidden dimension size $d$.

\subsection{Stage 2: Grid Processing}
\subsubsection{Grid Shaping}
\label{sec:grid_shaping}
The original simulations contain a large number of grid cells over the entire globe, 
resulting in substantial spatial redundancy and high computational costs for model training and deployment. 
We therefore compress the encoded simulations into a configurable compact latent grid. Our ablation study (Section~\ref{exp:ablation}) also confirms the benefit of using the reduced grid size.

Specifically, bilinear interpolation is applied to both the simulation coordinate grid and its encoded representation:
\begin{equation}\overline{\mathbf{X}}_\mathrm{sim}
    =
    \mathcal{I}_{h,w}(\mathbf{X}_\mathrm{sim}),
    \qquad
    \mathbf{P}^{(0)}
    =
    \mathcal{I}_{h,w}(\mathbf{Z}_\mathrm{sim})
    +
    \mathbf{E}_{p},
\end{equation}
where $\mathcal{I}_{h,w}$ denotes bilinear interpolation to a configurable grid shape $h\times w$, and $\mathbf{E}_{p}\in\mathbb{R}^{h\times w\times d}$ is a learnable residual embedding.
$\mathbf{P}^{(0)}$ is the initial state of the shared latent grid.
Based on the equation, each embedding in $\mathbf{P}^{(0)}$ is directly derived from the corresponding sub-region of the encoded simulations.
The reshaped grid therefore retains the global spatial pattern provided by the process-based simulation while serving as a compact base representation for subsequent chamber absorbing and propagation.

\subsubsection{Chamber Absorbing}
\label{sec:chamber_absorbing}
Since most chamber measurements are collected at irregular off-grid locations and cannot be directly aligned with the reshaped simulation grid.
We first assign each chamber observation to its nearest grid embedding according to geographic coordinates.
For an embedding $m$ in $\mathbf{P}^{(0)}$, let $\mathcal{N}(m)$ denote the set of chamber context observations assigned to it.

Each grid embedding then absorbs the corresponding chamber information through a multi-head cross-attention (MHCA). Here, the grid embedding serves as the query, while the assigned chamber representations serve as keys and values:
\begin{equation}
    \mathbf{P}_{m}
    =
    \operatorname{MHCA}
    \left(
        \mathbf{P}^{(0)}_{m},
        \mathbf{Z}_{\mathrm{obs},\mathcal{N}(m)},
        \mathbf{Z}_{\mathrm{obs},\mathcal{N}(m)}
    \right).
\end{equation}


This local attention mechanism avoids the construction of dense interactions between every chamber site and every simulation grid cell.
It also prevents sparse chamber observations from 
overwriting the representation of an entire coarse simulation region.
Instead, it enables chamber information to be effectively incorporated into the corresponding local latent grid.

\subsubsection{Chamber Propagation}
\label{sec:chamber_propagation}
The chamber absorbing introduces observational corrections only into the grid embeddings associated with observed chamber sites.
We further propagate such influence across time and space through an ODE-based temporal update followed by top-$k$ spatial self-attention.

Compared with discrete temporal structures (e.g., RNNs and Transformers), the ODE-based temporal module models latent dynamics as a continuous evolution process, enabling smooth propagation of chamber-informed representations across time. This formulation is particularly well suited to environmental systems, whose underlying physical and biogeochemical processes evolve continuously. Furthermore, the continuous-time formulation explicitly models the rate of change in the latent ecosystem state and thus can naturally facilitate the incorporation of temperature-inspired temporal physical constraints, such as the $\mathbf{Q}_{10}$ principle, as discussed in Section~\ref{sec:decoder}. 

Specifically, let $\mathbf{S}_{t-1}$ denote the latent grid state carried from the previous month, and let $\mathbf{P}^{c}$ denote the chamber-informed representation constructed from the current-month simulation and observation contexts.
We introduce a continuous latent trajectory $\mathbf{S}_{t}(\tau)$ over a normalized interval $\tau\in[0,1]$ with function $F_{\omega}$:
\begin{equation}
    \frac{d\mathbf{S}_{t}(\tau)}{d\tau}
    =
    F_{\omega}
    \left(
        \left[
            \mathbf{S}_{t}(\tau);
            \mathbf{P}^{c}
        \right]
    \right),
    \qquad \tau\in[0,1],
\end{equation}
with the initial condition:
    $\mathbf{S}_{t}(0)=\mathbf{S}_{t-1}$.
Here, $t$ indexes the discrete month in the input sequence, and $\tau$ is an internal continuous-time variable describing the latent transition from month $t-1$ to $t$.
The function $F_{\omega}$ is a learnable neural embedding parameterized by $\omega$.
It takes the evolving latent state $\mathbf{S}_{t}(\tau)$ and the chamber-informed current-month context $\mathbf{P}^{c}$ as inputs and predicts the instantaneous rate of change of each grid embedding.
In our implementation, $F_{\omega}$ is parameterized by an MLP and is applied consistently across the shared latent grid, where it simply concatenates the two inputs together and produces an output with the same shape as $\mathbf{S}_{t}(\tau)$.

The current-month latent state is obtained by integrating the learned dynamics over the normalized interval:
\begin{equation}
    \mathbf{S}_{t}
    =
    \mathbf{S}_{t}(1)
    =
    \operatorname{ODESolver}
    \left(
        F_{\omega},
        \mathbf{S}_{t-1},
        \mathbf{P}^{c},
        [0,1]
    \right).
\end{equation}
For the first month of each sequence, $\mathbf{S}_{0}$ is initialized
as a zero tensor.
In our implementation, we adopt the fourth-order Runge-Kutta (RK4) method~\cite{rk4} as the ODE solver, which provides a differentiable and computationally efficient approximation of the continuous latent dynamics.


After the temporal update, we apply top-$k$ spatial multi-head self-attention (MHSA) over the complete latent grid, $\widetilde{\mathbf{S}}_{t}
    =
    \operatorname{MHSA}
    \left(
        \mathbf{S}_{t};M
    \right).$ 
For each query and attention head, only the $M$ largest attention scores are retained.
This operation propagates chamber-informed corrections beyond the directly observed regions while preventing them from being excessively diluted across the entire latent grid, as may occur with full self-attention.

\subsection{Stage 3: Nearest-Neighbor Decoding}
\label{sec:decoder}
Let $(\mathrm{s_{q}}, \mathbf{X}_{q})\in\mathcal{V_\mathrm{obs}}$ denote the input features of the target sites in a specific month. 
To ensure that target-site embeddings lie in the same space as the obtained context embeddings for the attention mechanism,  
we use a placeholder uptake value of zero when embedding the target site, as  
\begin{equation}
    \mathbf{Z}_{q}
    =
    \phi^{o}_{xy}
    \left(
        \left[
            \phi_s(\mathrm{s_{q}});
            \phi_x(\mathbf{X}_{q});
            \phi_y^{o}(\mathbf{0})
        \right]
    \right).
\end{equation}

For each target site $k$, we use its geographic coordinates to retrieve the $K$ nearest embeddings from the shared latent grid.
Let $\mathcal{G}_{K}(k)$ denote their indices.
The target representation embeddings are obtained through cross-attention:
\begin{equation}
    \mathbf{H}_{k}
    =
    \operatorname{MHCA}
    \left(
        \mathbf{Z}_{q,k},
        \widetilde{\mathbf{S}}_{t,\mathcal{G}_{K}(k)},
        \widetilde{\mathbf{S}}_{t,\mathcal{G}_{K}(k)}
    \right).
    \label{eq:dec}
\end{equation}

By performing cross-attention over the $K$ nearest latent grid neighbors, it retrieves the most spatially relevant chamber-informed representations and uses them to produce localized predictions.
This attention-based decoder also enables methane uptake prediction at arbitrary locations. 
Finally, the decoded target representation $\mathbf{H}_{k}$ is mapped to the parameters of a linear heteroscedastic Gaussian distribution, 
$[\boldsymbol{\mu}_{k},\mathbf{v}_{k}]
    =
    \mathbf{W}_{o}\mathbf{H}_{k}+\mathbf{b}_{o},$ 
where $\mathbf{W}_{o}$ and $\mathbf{b}_{o}$ are the learnable weight matrix and bias of the linear layer, $\boldsymbol{\mu}_{k}$ represents the predicted methane uptake, and $\mathbf{v}_{k}$ parameterizes its uncertainty.
The predictive standard deviation is computed as
$\boldsymbol{\sigma}_{k}
    =
    \sqrt{\operatorname{Softplus}(\mathbf{v}_{k})}.
$
The predictive distribution is therefore:
\begin{equation}
    p_{\theta}
    \left(
        y_{obs}^{\mathrm{k}}
        \mid
        \mathcal{D}_{\mathrm{sim}},
        \mathcal{C}_{\mathrm{obs}},
        \mathbf{X}_{q,k}
    \right)
    =
    \mathcal{N}
    \left(
        \boldsymbol{\mu}_{k},
        \boldsymbol{\sigma}_{k}^{2}
    \right).
\end{equation}


The prediction objective is supervised exclusively by available chamber measurements 
using the negative log-likelihood loss~\cite{nll}: 
\begin{equation}    \mathcal{L}_{\mathrm{NLL}}
    =
    -
    \frac{1}{|\mathcal{V}_{\mathrm{obs}}|}
    \sum_{k\in{\mathcal{V}_{\mathrm{obs}}}}
    \log
    p_{\theta}
    \left(
        y^{k}_{\mathrm{obs}}
        \mid
        \mathcal{D}_{\mathrm{sim}},
        \mathcal{C}_{\mathrm{obs}},
        \mathbf{X}_{q,k}
    \right).
\end{equation}


\paragraph{Temperature-inspired Embedding Consistency}
\label{sec:q10}
Temperature is a major control on ecosystem reaction rates and generally promotes both methane emissions and uptake by accelerating underlying biochemical processes~\cite{uncertainty}. 
However, methane activities are governed by complex biogeochemical processes and depend on many interacting environmental factors beyond temperature alone. 
Consequently, a simple physical constraint 
that imposes a fixed relationship between temperature and methane flux is unlikely to characterize their relationship consistently across global ecosystems.

Motivated by the $\mathbf{Q}_{10}$ principle~\cite{q10_1},
in which the biogeochemical reaction rate can be induced by a $\mathbf{Q}_{10}$ coefficient in the formulation: $\mathbf{R} \left( \mathbf{T} + 10\right) = \mathbf{Q}_{10} \times \mathbf{R}\left( \mathbf{T}\right)$.
Here, $\mathbf{R}$ represents the reaction rate, and $\mathbf{T}$ and $\mathbf{T} + 10$ are the current temperature and the temperature up $10^\circ$ C.
We therefore introduce a temperature-response consistency regularizer on the target latent embeddings rather than directly constraining methane uptake predictions.  
The latent embeddings encode richer biochemical and environmental states, enabling the regularizer to encourage biologically plausible temperature responses without enforcing a rigid relationship between temperature and methane uptake. 
Enforcing consistency between embeddings at $\mathbf{T}$ and $\mathbf{T} + 10$ discourages arbitrary representation shifts under temperature perturbations and promotes a smoother temperature-response structure while preserving the flexibility of the prediction head.

Specifically, for each target site input $\mathbf{X}_{q,k}$, we construct a counterfactual input $\mathbf{X}^{+10}_{q,k}$ by increasing its temperature by $10^\circ$C while fixing all other variables.
The original and counterfactual inputs are independently encoded and decoded against the same nearest-neighbor latent grid, following Eqs.~\ref{eq:sim_enc}-\ref{eq:dec}, which produce embeddings $ \mathbf{H}_{k}$ and $ \mathbf{H}^{+10}_{k}$, respectively. 
Then we define the latent consistency loss to constrain the  impact of temperature perturbation on target embeddings in a systematic and learnable manner: 
\begin{equation}
    \mathcal{L}_{temp}
    =
    \frac{1}{|\mathcal{V}_{\mathrm{obs}}|}
    \sum_{k\in{\mathcal{V}_{\mathrm{obs}}}}
    \left\|
        \mathbf{H}^{+10}_{k}
        -
        r_{k}\mathbf{H}_{k}
    \right\|_2^2. 
\end{equation}

We also implement a variant in which the consistency constraint is imposed directly on the latent grid dynamics $\frac{d\mathbf{S}_{t}(\tau)}{d\tau}$, obtained through the ODE-based structure. We will compare the two variants in Section~\ref{exp:ablation}.

Prior studies show that 
$\mathbf{Q}_{10}$ estimates can vary substantially across methane emission and consumption, as well as across ecosystems and environmental conditions~\cite{q10_1,q10_2,q10_3,q10_4}. 
A fixed $\mathbf{Q}_{10}$ is therefore difficult to justify for every grid cell or chamber site.
Hence, we learn an ecosystem-dependent scaling factor $r_{k}$:
\begin{equation}
    r_{k}= 1 +
    \mathrm{softplus}
    \left(
        g_{\psi}(\mathbf{a}_{k})
    \right),
\end{equation}
where $\mathbf{a}_{k}$ contains $\mathrm{s}_{q,k}$ and the static environmental features that represent the features of that location, such as vegetation type, climate type, and so on.
The function $g_{\psi}$ is an MLP that maps these features to a scalar response coefficient. 
Following the well-established understanding of $\mathbf{Q}_{10}$~\cite{q10_1}, 
the softplus transformation ensures that $r_{k}>1$, encouraging a positive amplification of the latent response to a $10^\circ$C temperature perturbation without imposing an artificial upper bound. 
The final training objective is
$
\mathcal{L}
=
\mathcal{L}_{\mathrm{NLL}}
+
\lambda\mathcal{L}_{\mathrm{temp}},
$
where $\lambda$ controls the contribution of the temperature response regularization in the target latent space.

%% file: source-files/experiment.tex
\section{Evaluation}

\subsection{Evaluation Setup}
\label{evaluate:setup}
\paragraph{Datasets.}
As mentioned in Section~\ref{sec:tem}, we use the output of the TEM model~\cite{tem} as our gridded simulations dataset. 
We use a harmonized chamber dataset compiled from published studies~\cite{oh2026revising,chamber2} as our observational dataset. 
We manually check and apply quality-control procedures to exclude potentially unreliable records, such as values derived from seasonal averages over selected months rather than direct monthly measurements.
Both datasets cover data from 1979 to 2025.
Unlike the temporally and spatially complete TEM simulation dataset, the chamber records have site-specific temporal coverage and contain missing measurements.
We use 17 environmental methane-related drivers as input, including static features 
and climatic forcing. Detailed information about the dataset preparation can be found in the Appendix~\ref{app:dataset}. 

\paragraph{Evaluation Tasks.}
We evaluate all models under temporal and random spatial extrapolation.
For temporal extrapolation, the chamber records at each site are chronologically divided into training and test sets.
The first six-sevenths of the available annual records are used for training, while the remaining one-seventh is reserved for testing.
For random spatial extrapolation, we divide the unique chamber sites into five non-overlapping folds using a fixed random seed.
For each fold, four subsets of sites are used for training, and the remaining subset is used for testing.
We repeat this process over all five folds and report the average performance.
For both tasks, normalization statistics are computed only from the corresponding training data and then applied to the test data.

\paragraph{Baselines.}
We compare \model against LSTM~\cite{lstm} and Transformer~\cite{transformer}, which have been used in prior methane-related studies~\cite{ml3,ml5,ml4}, as well as recent state-of-the-art time-series and spatio-temporal models, including iTransformer~\cite{itransformer}, TimeXer~\cite{timexer}, TimeMixer~\cite{timemixer}, DUET~\cite{duet}, ST-SSDL~\cite{st-ssdl}, and FlowMixer~\cite{flowmixer}.
We further compare \model with neural process (NP) baselines, including CNP~\cite{cnp}, ANP~\cite{anp}, TNP~\cite{TNP}, and Gridded TNP~\cite{np2}.

\paragraph{Metrics and Implementation.}
We report root mean squared error (RMSE) and the coefficient of determination ($R^2$).
Lower RMSE and higher $R^2$ indicate better predictive performance.
Unless otherwise specified, \model uses a $32\times64$ shared latent
grid shape, three attention layers with eight heads, top-$k$ spatial self-attention with $M=50$, $k$ nearest latent-grid neighbors with $k=1$ during decoding, and $ \lambda=0.1$.
During training, 
30\%--50\% of the training chamber observations are randomly sampled as the context set, and the remaining are used as prediction targets.
The partition is resampled across training iterations.
All models use a hidden dimension of 128 and are trained for 100 epochs with AdamW~\cite{adamw} and an initial learning rate of $5\times10^{-4}$.
To ensure a fair comparison, each baseline model is first pretrained on the TEM dataset and subsequently fine-tuned on the chamber dataset, after which its performance is evaluated on the corresponding test chamber set.
All experiments are conducted on a single NVIDIA A100 GPU using CUDA 12.4.
We repeat each experiment over five random seeds and report the average results.
Our dataset and source code are publicly available on Zenodo.\footnote{Dataset and code link:\url{https://zenodo.org/records/21603304}}
Further experimental results are provided in Appendix~\ref{app:secb}.

\subsection{Main Results}
Table~\ref{tab:main_results} shows the predictive performance of all methods in both temporal and spatial extrapolations.
\model consistently outperforms all baselines under both evaluation settings.
For temporal extrapolation, \model reduces RMSE by 10.5\% relative to the strongest baseline and improves $R^2$ from 0.38 to 0.51.
Spatial extrapolation is more challenging because the test sites are completely unseen during training.
Nevertheless, \model achieves an RMSE of 1.62 and an $R^2$ of 0.16, improving over the strongest baseline results of 1.67 and 0.12, respectively.
In temporal extrapolation, the improvement indicates that integrating the temporally continuous simulations and sparse chamber observations better captures the seasonal dynamics of methane uptake.
In spatial extrapolation, these results demonstrate that our designed shared latent grid with propagated chamber-informed corrections can extend to geographically unobserved locations and achieve strong predictive performance beyond the observed chamber sites.

We also directly evaluate TEM by matching chamber observations to their nearest TEM grid cells based on spherical distance.
The substantially higher RMSE and negative $R^2$ values in both evaluation settings reveal the large discrepancies between coarse-resolution simulations and local chamber observations.
These results further highlight the necessity of integrating observational information to correct simulation biases at the chamber scale.

In contrast, the consistently weaker results shown in all general time-series models indicate that pretraining and fine-tuning method processes the two data sources in separate stages, preventing direct interaction between their representations and limiting cross-source knowledge transfer.
Notably, recent time-series and spatiotemporal baselines do not consistently outperform the simpler LSTM, suggesting that more sophisticated sequence modeling alone is insufficient for this task.
It also suggests that fine-tuning the limited chamber observations on sophisticated models may induce substantial parameter shifts that overfit the models, resulting in negative transfer and potentially degrading predictive performance.

Furthermore, to ensure a fair comparison in terms of access to chamber information, we augment LSTM and TimeXer with nearest-chamber residuals during fine-tuning and inference, and evaluate NP baselines using the same chamber context as \model.
As shown in Table~\ref{tab:main_results}, residual augmentation degrades the predictive performance of both LSTM and TimeXer in both evaluation settings.
This indicates that simply incorporating chamber residuals as additional input features is insufficient to reconcile the discrepancies between coarse simulations and local observations.
Compared with residual augmentation, NP baselines provide a more natural mechanism for incorporating contextual chamber observations.
Among the NP baselines, TNP achieves the best temporal extrapolation performance, with an RMSE of 1.24 and an $R^2$ of 0.38.
However, given the same chamber context, \model consistently outperforms all NP baselines in both evaluation settings by absorbing chamber information into a simulation-initialized latent grid and propagating it across space and time.
These results highlight that access to both information sources alone is insufficient and that how they are integrated plays a critical role in predictive performance.

\begin{table}[!t]
\small
\centering
\caption{Predictive performance in temporal and random spatial
extrapolation.}
\label{tab:main_results}
\begin{tabular}{lcccc}
\toprule
& \multicolumn{2}{c}{Temporal}
& \multicolumn{2}{c}{Spatial} \\
\cmidrule(lr){2-3}\cmidrule(lr){4-5}
Method & RMSE $\downarrow$ & $R^2$ $\uparrow$
       & RMSE $\downarrow$ & $R^2$ $\uparrow$ \\
\midrule
TEM      & 6.58 & -16.36 & 6.02 & -14.93 \\
\midrule
LSTM\cite{lstm}         & \underline{1.26} & \underline{0.36} & 1.71 & 0.09 \\
Transformer\cite{transformer}  & 1.30 & 0.31 & 1.68 & 0.07 \\
iTransformer\cite{itransformer} & 1.54 & 0.05 & 1.78 & -0.02 \\
TimeXer\cite{timexer}      & 1.50 & 0.10 & \underline{1.67} & \underline{0.12} \\
TimeMixer\cite{timemixer}    & 1.56 & 0.02 & 1.68 & 0.08 \\
DUET\cite{duet}         & 1.47 & 0.15 & 1.69 & 0.08 \\
ST-SSDL\cite{st-ssdl}      & 1.29 & 0.33 & 1.76 & 0.01 \\
FlowMixer\cite{flowmixer}    & 1.48 & 0.12 & 1.68 & 0.10 \\
\midrule
LSTM + residual    & 1.43 & 0.18  & 1.76 & 0.05 \\
TimeXer + residual & 1.73 & -0.20 & 1.70 & 0.08 \\
CNP~\cite{cnp}         & 1.32 & 0.30 & 1.69 & 0.09 \\
ANP~\cite{anp}         & 1.34 & 0.27 & 1.70 & 0.09 \\
TNP~\cite{TNP}         & \underline{1.24} & \underline{0.38} & 1.69 & 0.08 \\
Gridded TNP~\cite{np2} & 1.33 & 0.30 & 1.68 & 0.08 \\
\midrule
\textbf{\model}       & \textbf{1.11} & \textbf{0.51}
             & \textbf{1.62} & \textbf{0.16} \\
\bottomrule
\end{tabular}
\end{table}

\subsection{Model Analysis}
In this section, we use the out-of-fold predictions from the five-fold spatial extrapolation experiment to evaluate \model across all chamber sites.
\begin{figure}[!t]
    \centering
    \includegraphics[width=0.85\linewidth]{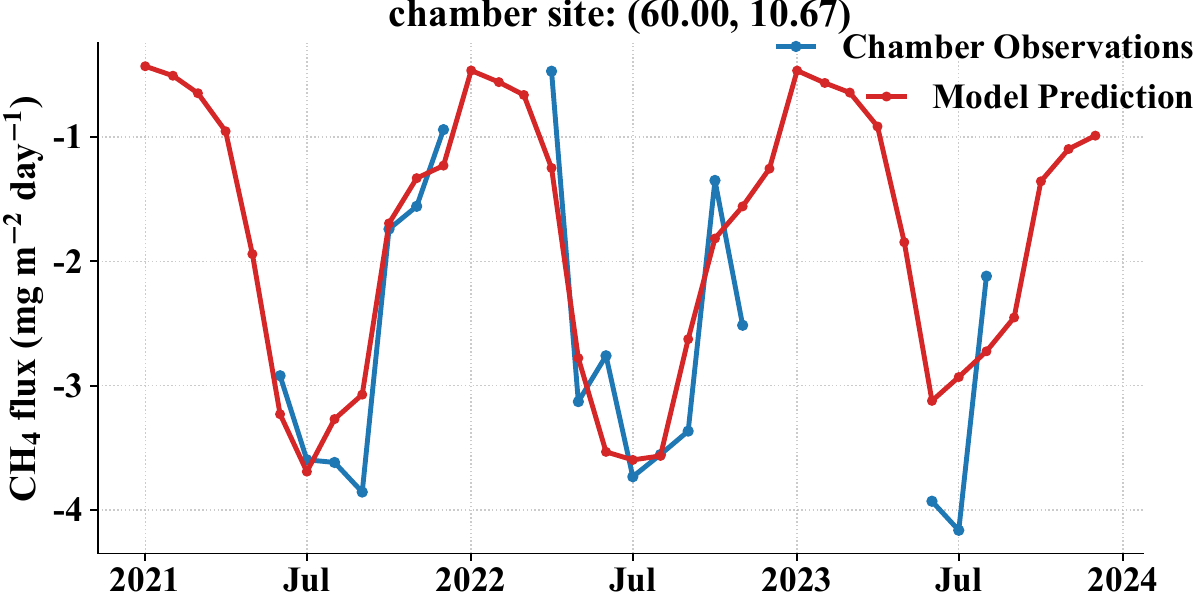}
    \caption{Chamber site time series from spatial extrapolation.}
    \label{fig:chamber_example}
\end{figure}

\paragraph{Site-Level Prediction Analysis.} Figure~\ref{fig:chamber_example} compares the predicted and observed methane uptake time series at a chamber site in (60.00, 10.67), Norway. 
Despite being geographically unseen during training, \model can still accurately capture both the multi-year temporal dynamics and the magnitude of methane uptake. 
This result illustrates that the shared latent representation jointly learned from TEM simulations and chamber observations can effectively generalize to unobserved locations. 

\begin{figure*}[t]
    \centering
    
    \begin{subfigure}[t]{0.35\textwidth}
        \centering
        \includegraphics[width=\linewidth]{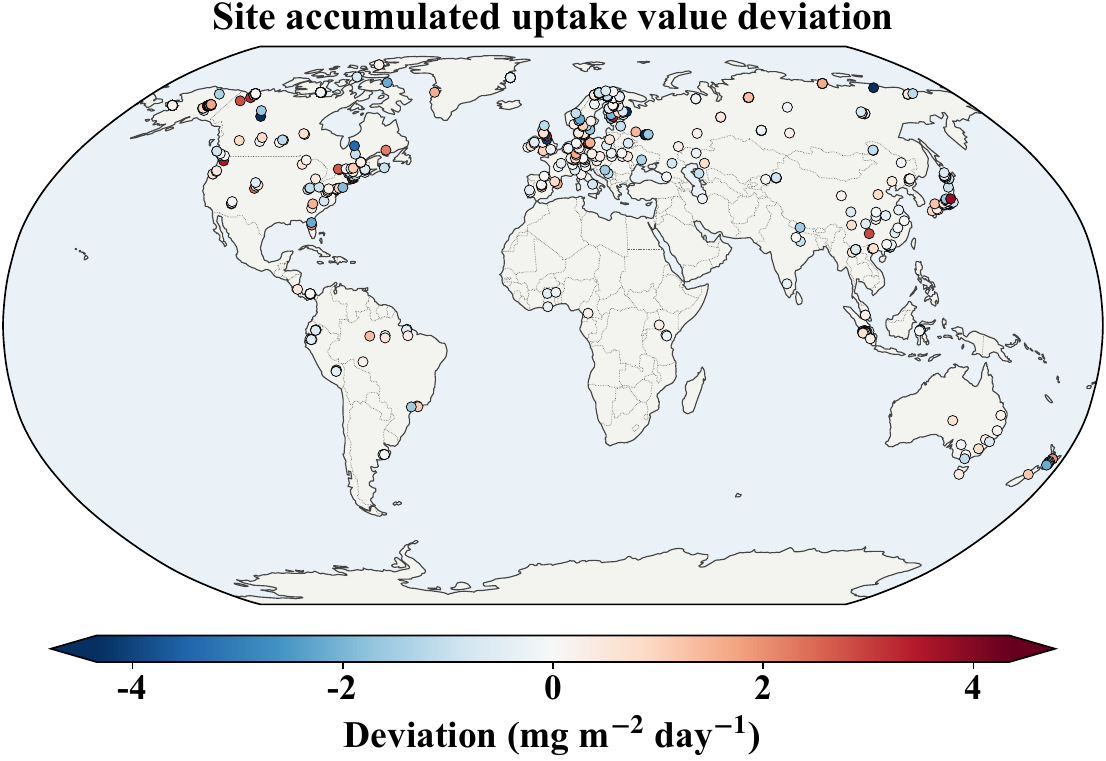}
        \caption{Spatial distribution of site-level deviation.}
    \end{subfigure}
    \hspace{0.02\columnwidth}
    \begin{subfigure}[t]{0.40\textwidth}
        \centering
        \includegraphics[width=\linewidth]{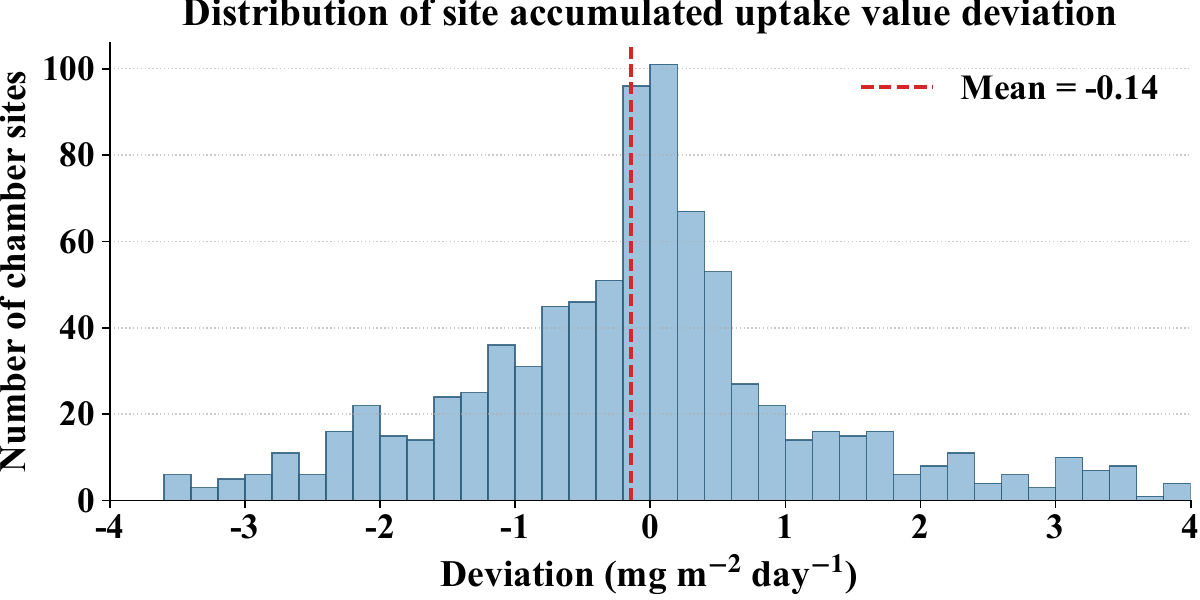}
        \caption{Numeric distribution of site-level deviations.}
    \end{subfigure}
    \caption{Site-level evaluation of \model.}
    \label{fig:site_analysis}
\end{figure*}

\paragraph{Performance across global chamber sites.}
Figure~\ref{fig:site_analysis}(a) presents the geographical distribution of all chamber sites and the site-level accumulated deviation between predicted and observed methane uptake, while Figure~\ref{fig:site_analysis}(b) summarizes the distribution of these deviations across sites.
The deviations at all sites fall between ($-4$, $4$), with most markers in Figure~\ref{fig:site_analysis}(a) exhibiting colors close to white, indicating relatively small site-level biases.
Consistently, the distribution in Figure~\ref{fig:site_analysis}(b) is concentrated around zero, with a mean deviation of $-0.14~\mathrm{mg\,m^{-2}\,day^{-1}}$, demonstrating limited systematic bias across all the chamber sites.
The slightly negative mean deviation nevertheless suggests a weak tendency to overestimate methane uptake, which may contribute to a modest overestimation of the global uptake budget.

\paragraph{Feature Partial Dependence Analysis.}

\begin{figure}[t]
    \centering
    \begin{subfigure}[t]{0.45\columnwidth}
        \centering
        \includegraphics[width=\linewidth]{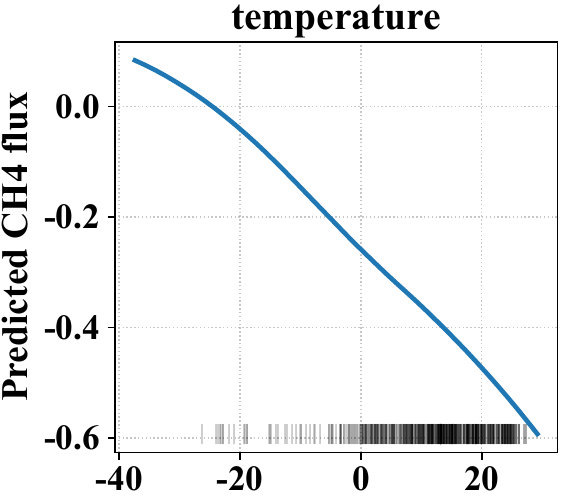}
    \end{subfigure}
    \hspace{0.02\columnwidth}
    \begin{subfigure}[t]{0.45\columnwidth}
        \centering
        \includegraphics[width=\linewidth]{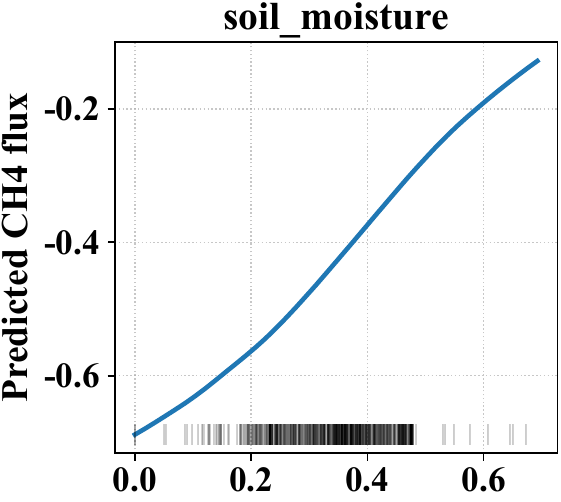}
    \end{subfigure}
    \caption{PDPs of temperature and soil moisture.}
    \label{fig:pdp_partial}
\end{figure}

We then use partial dependence plots (PDPs) to examine the sensitivity of \model predictions to individual environmental drivers.
For each feature, we generate 50 evenly spaced values covering its observed range.
At each value, we replace the selected feature for all input samples while keeping the remaining features unchanged, and then average the resulting predictions.
The resulting curve therefore summarizes the marginal response learned by \model for that feature. 
We focus on \texttt{temperature} and \texttt{soil\_moisture} in this section. The rug marks along the bottom of each plot show the distribution of the corresponding input feature, providing context for interpreting the model response across the observed feature range.

Temperature produces one of the largest variations in predicted methane flux.
As shown in Figure~\ref{fig:pdp_partial} (a), the predicted flux becomes progressively more negative as temperature increases, indicating that more methane has been consumed, as methane-oxidizing microorganisms will become more active.
In contrast, Figure~\ref{fig:pdp_partial} (b) shows that the predicted flux becomes less negative with increasing soil moisture, indicating weaker methane consumption.
This response is consistent with the role of soil moisture in regulating methane and oxygen transport: wetter soils restrict gas (especially oxygen) diffusion through soil pore spaces and thereby limit aerobic methane oxidation.
Together, these PDPs suggest that \model learns feature-response patterns that are qualitatively consistent with methane uptake mechanisms~\cite{pdp_prove}. 
Jointly learning with process-based simulations contributes to this behavior by exposing the model to physically informed environmental responses, thereby improving its generalizability beyond the observed chamber sites.

\subsection{Ablation Study}
\label{exp:ablation}

\subsubsection{Component Ablation}
\begin{table}[t]
    \centering
    \caption{Ablation study of individual model components.}
    \label{tab:arch_ablation}
    \begin{tabular}{lcccc}
        \toprule
        \multirow{2}{*}{Variant}
        & \multicolumn{2}{c}{Temporal}
        & \multicolumn{2}{c}{Spatial} \\
        \cmidrule(lr){2-3} \cmidrule(lr){4-5}
        & RMSE & $R^2$ & RMSE & $R^2$ \\
        \midrule
        No simulation init. & 1.19 & 0.43 & 1.64 & 0.13 \\
        No absorption       & 1.26 & 0.36 & 1.65 & 0.12 \\
        No propagation      & 1.16 & 0.46 & 1.65 & 0.11 \\
        No temp. consistency & 1.21 & 0.40 & 1.64 & 0.13 \\
        \midrule
        Full model & \textbf{1.11} & \textbf{0.51}
                   & \textbf{1.62} & \textbf{0.16} \\
        \bottomrule
    \end{tabular}
\end{table}

We first conduct an ablation study to investigate the contribution of each model component. All variants follow the same evaluation protocol introduced in Section~\ref{evaluate:setup}. 

As shown in Table~\ref{tab:arch_ablation}, removing any integration component degrades performance. Removing chamber absorption reduces temporal $R^2$ from 0.51 to 0.36, while removing spatial propagation reduces spatial $R^2$ from 0.16 to 0.11. Notably, the full integration architecture without temperature consistency still outperforms the strongest baseline in each task. These results demonstrate that both the integration architecture and the temperature consistency regularizer contribute to the performance gains.

\begin{table}[!h]
\centering
\small
\caption{Hyperparameter sensitivity of \model. The best configuration is marked by $\dagger$.}
\label{tab:ablation}
\begin{tabular}{llcccc}
\toprule
Component & Variant
& \multicolumn{2}{c}{Temporal}
& \multicolumn{2}{c}{Spatial} \\
\cmidrule(lr){3-4}\cmidrule(lr){5-6}
& & RMSE $\downarrow$ & $R^2$ $\uparrow$
  & RMSE $\downarrow$ & $R^2$ $\uparrow$ \\
\midrule
\multirow{4}{*}{Latent-grid size}
& $16\times32$   & 1.27 & 0.35 & 1.63 & 0.15 \\
& $32\times64^\dagger$ & \textbf{1.11} & \textbf{0.51}
                           & \textbf{1.62} & \textbf{0.16} \\
& $64\times128$  & 1.19 & 0.43 & 1.63 & 0.15 \\
& $278\times718$ & 1.24 & 0.38 & 1.69 & 0.09 \\
\midrule
\multirow{4}{*}{Top-$k$ propagation}
& $M=25$  & 1.21 & 0.41 & \textbf{1.61} & \textbf{0.16} \\
& $M=50^\dagger$ & \textbf{1.11} & \textbf{0.51}
                  & 1.62 & \textbf{0.16} \\
& $M=100$ & 1.27 & 0.36 & 1.64 & 0.13 \\
& $M=200$ & 1.20 & 0.42 & 1.63 & 0.14 \\
\midrule
\multirow{3}{*}{Temp. consistency}
& None          & 1.21 & 0.41 & 1.63 & 0.14 \\
& Grid-level    & 1.19 & 0.43 & 1.63 & 0.14 \\
& Target-level$^\dagger$
                & \textbf{1.11} & \textbf{0.51}
                & \textbf{1.62} & \textbf{0.16} \\
\midrule
\multirow{2}{*}{Temporal update}
& GRU           & 1.13 & 0.48 & 1.64 & 0.13 \\
& Neural ODE$^\dagger$
                & \textbf{1.11} & \textbf{0.51}
                & \textbf{1.62} & \textbf{0.16} \\
\bottomrule
\end{tabular}
\end{table}

\subsubsection{Hyperparameter Sensitivity}
Table~\ref{tab:ablation} evaluates four major architectural hyperparameter choices of \model by varying one component at a time while keeping all other configurations fixed.

For the shared latent grid shape, the $32\times64$ grid achieves the best overall predictive performance while requiring substantially less computation than the original full-resolution grid ($278\times718$).
A smaller grid may discard important spatial information, whereas the full-resolution grid introduces greater redundancy.
The $32\times64$ configuration therefore provides an effective balance among spatial information preservation and computational efficiency.

For self-attention in chamber propagation, $M=50$ achieves the strongest temporal performance and offers the best overall trade-off across the two evaluation settings.
Although $M=25$ obtains a slightly lower spatial RMSE with the same $R^2$, its competitive spatial performance further indicates that accurate extrapolation requires the most related regional contextual information.
Increasing $M$ beyond 50 consistently degrades performance, suggesting that overly dense interactions may incorporate less relevant spatial information and dilute the sparse chamber-informed corrections propagated across the latent grid.

We further compare two implementations for the temperature-constrained embedding consistency.
The grid-level variant enforces temperature-response consistency across all cells of the shared latent grid, rather than only at the prediction target introduced in Section~\ref{sec:q10}.
Although the grid-level constraint promotes temperature consistency throughout the complete latent grid, it incurs substantially higher computational cost and does not improve predictive performance on our current test setting.
Grid-level consistency may remain useful for applications that prioritize globally coherent latent space, motivating more efficient and adaptive formulations.

Finally, we replace the neural ODE with a GRU~\cite{gru} to compare continuous and discrete temporal evolution.
The GRU produces a similar temporal RMSE but a lower temporal $R^2$ and weaker spatial extrapolation performance.
These results indicate that continuously evolving the latent state with the neural ODE provides a more robust representation of methane dynamics.

%% file: source-files/related_work.tex
\section{Related Work}
\paragraph{Neural Processes.}
Neural processes have been extensively studied, giving rise to numerous variants~\cite{TNP,cnp,anp}.
Attention-based~\cite{anp} and Transformer-based~\cite{TNP} variants improve context aggregation and model expressiveness.
Their ability to handle irregular observations has motivated environmental applications such as climate downscaling from coarse predictors to off-grid stations~\cite{np1,np2}.
We jointly use both gridded process-based simulations and sparse chamber observations as context in neural processes, leveraging a shared latent grid to reconcile the two sources.

\paragraph{Methane Flux Modeling.}
Global methane flux has been studied using both process-based models~\cite{tem,memo1,memo2} and increasingly data-driven approaches~\cite{sun2026x,methane1,methane2,methane3,dong_2026_24837603}.
CHAM-net~\cite{chamnet} transfers site-specific historical patterns to enhance site-level predictions for methane emission and consumption.
More broadly, knowledge-guided machine learning~\cite{kgml1,kgml2,kgml3} incorporates scientific knowledge into model architectures or learning objectives.
Our model also introduces a $\mathbf{Q}_{10}$-inspired constraint in the target latent space to encourage temperature-consistent representations.

%% file: source-files/conclusion.tex
\section{Limitations and Ethical Considerations}
The primary limitation is that \model is specifically designed and evaluated for a particular data setting: abundant coarse-resolution simulations paired with sparse fine-scale observations.
Its effectiveness under substantially different data regimes therefore remains to be investigated.
Nevertheless, this setting is common across environmental sciences, where simulations are often widely available while real-world observations remain sparse and costly to collect.
Consequently, \model provides a potentially transferable paradigm for integrating simulations and observations in other environmental applications.
A further limitation is that, despite the compact latent grid, training the attention-based framework still requires decent GPU resources.
Lastly, the datasets contain no personal information or human subjects and therefore pose minimal privacy or consent concerns.
\section{Generative AI Usage}
OpenAI ChatGPT and Codex were used as assistive tools for code development and debugging, figure preparation, and manuscript refinement.
All AI-assisted outputs were reviewed and revised by the authors, who take full responsibility for the content of this work.
\section{Conclusion}
We propose \model, a novel neural-process framework that jointly learns from coarse-grid process-based simulations and sparse chamber observations through a shared latent grid.
By propagating chamber-informed corrections and modeling continuous temporal evolution, \model supports methane-uptake prediction at unobserved locations and times.
Experiments demonstrate consistent improvements over baselines in all evaluation tasks.

%% file: source-files/appendix.tex
\section{Dataset Preparation}
\label{app:dataset}

\paragraph{Environmental Drivers.}
We use 17 environmental drivers, including 10 static features: elevation (\texttt{clelev}), soil texture (\texttt{Clay}, \texttt{Sand}, and \texttt{Silt}), soil pH (\texttt{Ph}), bulk density (\texttt{Bd}), soil organic carbon (\texttt{SOC}), vegetation (\texttt{vegetation\_type\_11}), land-surface vegetation coverage type (\texttt{cltveg}), climate types (\texttt{climatetype});
2 yearly dynamic features: atmospheric CH$_4$ and CO$_2$ concentrations (\texttt{ch4\_concentration} and \texttt{ko2\_concentration});
5 monthly dynamic features: precipitation (\texttt{precipitation}), solar radiation (\texttt{solar\_radiation}), temperature (\texttt{temperature}), vapor pressure (\texttt{vapor\_pressure}), and soil moisture (\texttt{soil\_moisture}). 
For data up to 2018, the drivers are obtained from the original $0.5^\circ$ ECMWF forcing dataset. From 2019 onward, we use ERA5 data at a native resolution of $0.25^\circ$ and regrid them to $0.5^\circ$ to maintain spatial consistency with the process-based simulations.

\paragraph{Chamber Data Preparation.}
The harmonized chamber datasets are collected from ~\cite{chamber1} and \cite{chamber2}.
We apply several additional quality-control procedures. Specifically, we retain chamber observations from upland ecosystems, remove records with missing coordinates or temporal information, and exclude sites whose monthly values may have been derived from seasonal averages rather than direct monthly measurements. We also inspect the global distribution of chamber sites to identify implausible coordinates. For example, the longitude of the Gisburn Forest site is corrected from $2.38^\circ$E to $2.38^\circ$W because the reported eastern coordinate places the site in the ocean. For each chamber observation, temperature is obtained directly from the original chamber record, while the remaining 16 drivers are matched from the corresponding $0.5^\circ$ grid according to its location and time.
Because the remaining environmental drivers are generally unavailable at individual chamber sites.
Static features are assigned by location, annual atmospheric concentrations by year, and monthly climate variables by year and month.
This matching procedure does not spatially aggregate the chamber flux: the measured flux remains a square-meter-scale target, while the gridded variables provide its environmental context.

\section{Additional Experimental Results}
\label{app:secb}

\subsection{Performance with Standard Deviations}
\label{app:std_results}

To demonstrate the robustness of our experimental results, we report the mean and standard deviation of predictive performance over five random seeds in Table~\ref{tab:std_results}.
These results are obtained from the same experiments and random seeds as those in Table~\ref{tab:main_results}, with standard deviations additionally reported to illustrate the variability across runs.

As shown in Table~\ref{tab:std_results}, most models exhibit relatively small variations across random seeds, particularly in spatial extrapolation.
Among all baselines, iTransformer exhibits the largest performance variability in temporal extrapolation, while TimeMixer and FlowMixer generally produce more stable results.
Although \model exhibits moderate variability in temporal extrapolation, it achieves consistently strong performance with low standard deviations in spatial extrapolation.

\begin{table*}[t]
\centering
\caption{Predictive performance in temporal and spatial extrapolation, reported as mean $\pm$ standard deviation over five random seeds.}
\label{tab:std_results}
\begin{tabular}{lcccc}
\toprule
& \multicolumn{2}{c}{Temporal}
& \multicolumn{2}{c}{Spatial} \\
\cmidrule(lr){2-3}\cmidrule(lr){4-5}
Method & RMSE $\downarrow$ & $R^2$ $\uparrow$ & RMSE $\downarrow$ & $R^2$ $\uparrow$ \\
\midrule
LSTM         & $1.26\pm0.014$ & $0.36\pm0.014$ & $1.71\pm0.014$ & $0.09\pm0.013$ \\
Transformer  & $1.30\pm0.019$ & $0.31\pm0.018$ & $1.68\pm0.030$ & $0.07\pm0.039$ \\
iTransformer & $1.54\pm0.076$ & $0.05\pm0.093$ & $1.78\pm0.010$ & $-0.02\pm0.018$ \\
TimeXer      & $1.50\pm0.019$ & $0.10\pm0.023$ & $\underline{1.67\pm0.009}$ & $\underline{0.12\pm0.011}$ \\
TimeMixer    & $1.56\pm0.012$ & $0.02\pm0.015$ & $1.68\pm0.008$ & $0.08\pm0.007$ \\
DUET         & $1.47\pm0.042$ & $0.15\pm0.050$ & $1.69\pm0.002$ & $0.08\pm0.004$ \\
ST-SSDL      & $1.29\pm0.035$ & $0.33\pm0.036$ & $1.76\pm0.010$ & $0.01\pm0.019$ \\
FlowMixer    & $1.48\pm0.003$ & $0.12\pm0.003$ & $1.68\pm0.005$ & $0.10\pm0.005$ \\
\midrule
LSTM + residual    & $1.43\pm0.031$ & $0.18\pm0.016$ & $1.76\pm0.006$ & $0.05\pm0.006$ \\
TimeXer + residual & $1.73\pm0.012$ & $-0.20\pm0.009$ & $1.70\pm0.007$ & $0.08\pm0.009$ \\
CNP         & $1.32\pm0.042$ & $0.30\pm0.038$ & $1.69\pm0.006$ & $0.09\pm0.006$ \\
ANP         & $1.34\pm0.038$ & $0.27\pm0.025$ & $1.70\pm0.011$ & $0.09\pm0.047$ \\
TNP         & $\underline{1.24\pm0.052}$ & $\underline{0.38\pm0.042}$ & $1.69\pm0.009$ & $0.08\pm0.008$ \\
Gridded TNP & $1.33\pm0.037$ & $0.30\pm0.036$ & $1.68\pm0.007$ & $0.08\pm0.009$ \\
\midrule
\textbf{\model} & $\mathbf{1.11\pm0.040}$ & $\mathbf{0.51\pm0.039}$ & $\mathbf{1.62\pm0.009}$ & $\mathbf{0.16\pm0.012}$ \\
\bottomrule
\end{tabular}
\end{table*}

\begin{figure}[htb]
    \centering
    \includegraphics[width=0.95\linewidth]{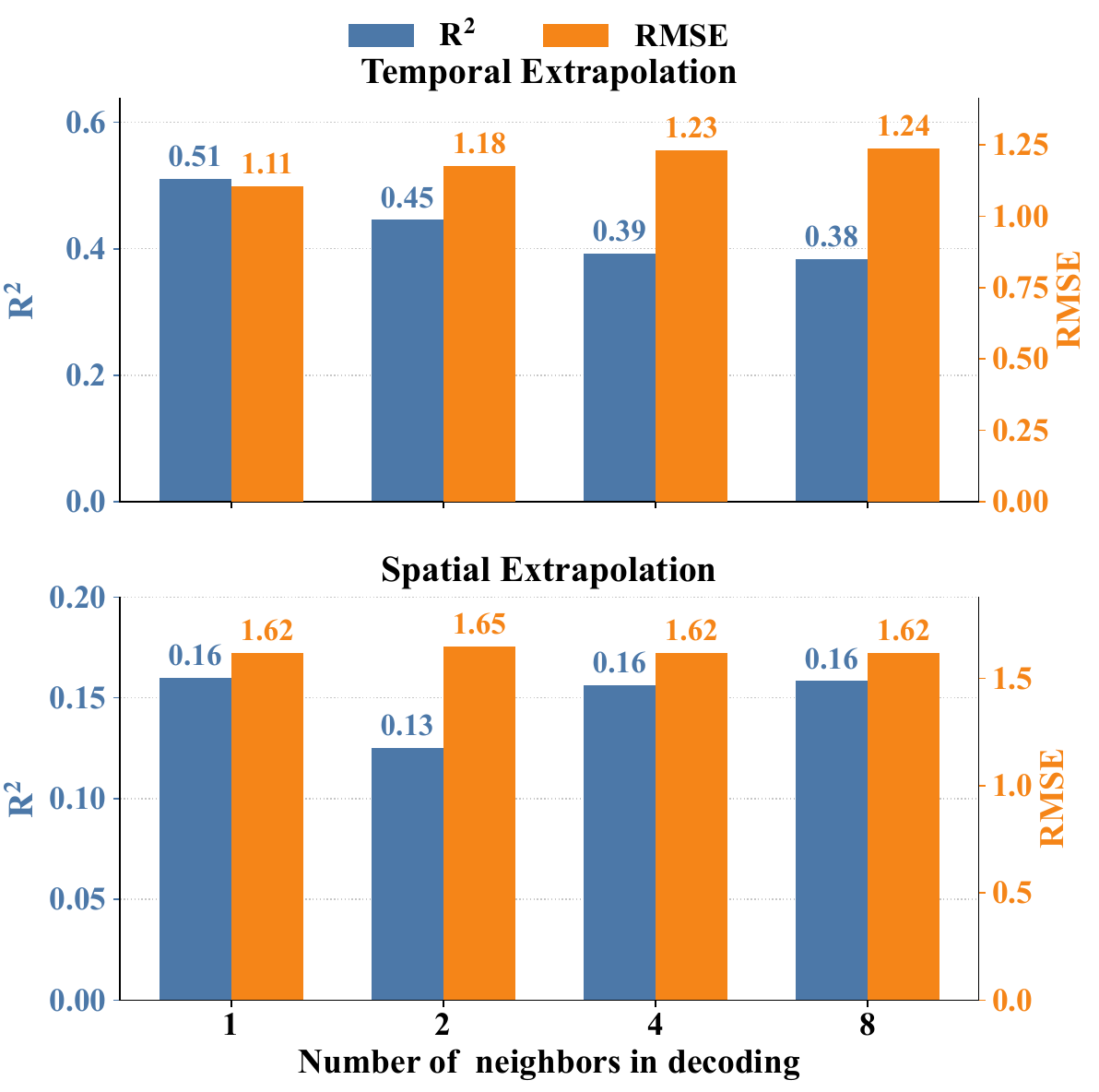}
    \caption{Ablation study on the number of nearest latent-grid neighbors used during decoding.}
    \label{fig:neighbors}
\end{figure}

\subsection{Effect of Decoding Neighbors}
\label{app:neighbor_decoding}

We evaluate $k\in\{1,2,4,8\}$ nearest latent-grid neighbors during decoding.
As shown in Figure~\ref{fig:neighbors}, temporal extrapolation performs best at $k=1$ and consistently deteriorates as $k$ increases.
Because each grid embedding already represents a relatively broad geographic region after grid shaping,
the nearest embedding therefore provides the most location-relevant context, whereas incorporating additional embeddings may mix information from more distant regions and dilute the local temporal signal.

Spatial extrapolation is less sensitive to $k$.
In particular, $k=4$ and $k=8$ achieve performance comparable to $k=1$, suggesting that neighboring embeddings can provide complementary regional context when predicting at unseen locations.
Overall, we use $k=1$ because it achieves the best temporal performance while remaining among the best configurations for spatial extrapolation.
The optimal neighbor size may vary with the spatial resolution and characteristics of other applications. We therefore retain $k$ as a configurable hyperparameter.

\subsection{Effect of Directly Adding Simulated Methane Flux in Baselines}
Because \model uses the gridded simulated methane flux $\mathbf{Y}_{\mathrm{sim}}$ as part of its global context, we further examine whether our baselines can obtain similar benefits by simply receiving the same information.
Specifically, we append the collocated simulated flux to the environmental drivers as an additional input feature, denoted by $\mathbf{X}+\mathbf{Y}_{\mathrm{sim}}$.

\begin{table*}[t]
\centering
\caption{Comparison of baselines using environmental
drivers alone ($\mathbf{X}$ only) and environmental drivers together with
the collocated simulated methane flux ($\mathbf{X}+\mathbf{Y}_{\mathrm{sim}}$).}
\label{tab:tem_y_baseline}
\begin{tabular}{lcccccccc}
\toprule
& \multicolumn{4}{c}{Temporal}
& \multicolumn{4}{c}{Spatial} \\
\cmidrule(lr){2-5}\cmidrule(lr){6-9}
& \multicolumn{2}{c}{$\mathbf{X}$ only}
& \multicolumn{2}{c}{$\mathbf{X}+\mathbf{Y}_{\mathrm{sim}}$}
& \multicolumn{2}{c}{$\mathbf{X}$ only}
& \multicolumn{2}{c}{$\mathbf{X}+\mathbf{Y}_{\mathrm{sim}}$} \\
Method
& RMSE & $R^2$ & RMSE & $R^2$
& RMSE & $R^2$ & RMSE & $R^2$ \\
\midrule
LSTM         & 1.27 & 0.35 & 1.29 & 0.33
             & 1.71 & 0.06 & \textbf{1.68} & \textbf{0.09} \\
Transformer  & 1.30 & 0.32 & 1.52 & 0.07
             & 1.69 & 0.07 & 1.73 & 0.05 \\
iTransformer & 1.54 & 0.05 & 1.55 & 0.04
             & 1.80 & -0.02 & \textbf{1.77} & \textbf{0.00} \\
TimeXer      & 1.50 & 0.10 & 1.66 & -0.10
             & 1.67 & 0.12 & 1.82 & -0.06 \\
TimeMixer    & 1.56 & 0.02 & 1.59 & -0.01
             & 1.71 & 0.08 & 1.68 & 0.08 \\
DUET         & 1.47 & 0.14 & 1.50 & 0.10
             & 1.73 & 0.08 & \textbf{1.69} & \textbf{0.09} \\
ST-SSDL      & 1.29 & 0.33 & \textbf{1.28} & \textbf{0.35}
             & 1.77 & 0.01 & \textbf{1.70} & \textbf{0.08} \\
FlowMixer    & 1.48 & 0.12 & 1.50 & 0.10
             & 1.72 & 0.10 & 1.68 & 0.10 \\
\bottomrule
\end{tabular}
\end{table*}

As shown in Table~\ref{tab:tem_y_baseline}, directly appending the simulated flux produces inconsistent results.
In the temporal task, only ST-SSDL improves, whereas the other seven baselines deteriorate after $\mathbf{Y}_{\mathrm{sim}}$ is added.
Several models obtain modest improvements in the spatial task, but the strongest $\mathbf{X}+\mathbf{Y}_{\mathrm{sim}}$ baseline reaches only an RMSE of 1.68 and an $R^2$ of 0.10, remaining below \model.
Therefore, the improvement of \model cannot be explained merely by its access to simulated methane flux.
When treated as a collocated scalar feature, the simulation $\mathbf{Y}_{\mathrm{sim}}$ neither preserves its global spatial structure nor provides a mechanism for reconciling simulation biases with sparse chamber observations. As evidenced by the degraded performance of most baselines after adding $\mathbf{Y}_{\mathrm{sim}}$, the distributional and spatial resolution mismatches persist even between chamber measurements and simulations from the corresponding grid cells, potentially introducing misleading signals during training. These results highlight the benefit of our joint learning framework, which preserves simulations as structured global context and reconciles the two data sources through the shared latent grid.

\subsection{Site-Level Performance}
\begin{figure}[h]
    \centering
    \includegraphics[width=0.9\linewidth]
    {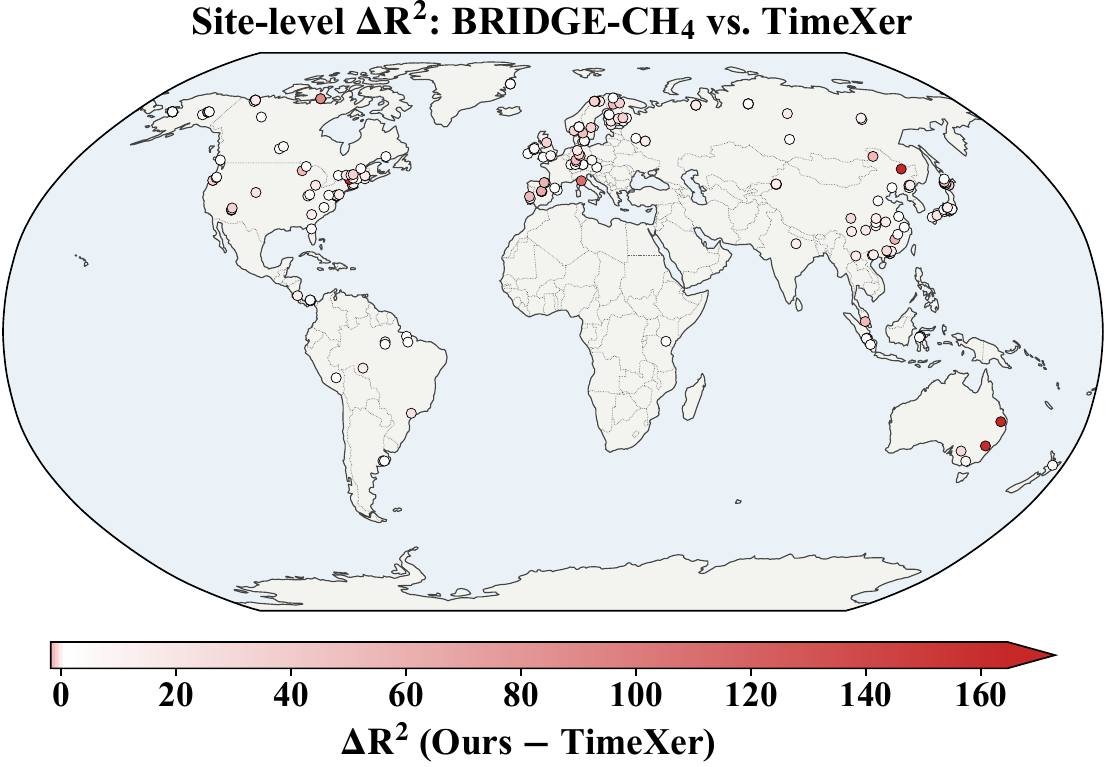}
    \caption{Site-level $\mathrm{R}^2$ differences between \model and TimeXer.
    Positive values indicate higher $\mathrm{R}^2$ for \model.}
    \label{fig:model_compare}
\end{figure}

To determine whether the aggregate improvements extend across individual chamber sites, Figure~\ref{fig:model_compare} reports the site-level $\mathrm{R}^2$ differences between \model and TimeXer~\cite{timexer}, which is the strongest spatial extrapolation baseline.

Because site-level $\mathrm{R}^2$ requires at least two valid monthly observations, fewer sites are included in this analysis than in Figure~\ref{fig:site_analysis}(a). As shown in Figure~\ref{fig:model_compare}, \model achieves a higher $\mathrm{R}^2$ than TimeXer at most sites, indicating that its overall improvement is geographically widespread rather than driven by a small subset of sites. 
Also, most markers are close to white, suggesting that the differences are generally modest, although they are predominantly in favor of \model. 
At several sites, the $\mathrm{R}^2$ improvement exceeds 100. These extreme differences occur when the observed methane uptake varies little across the available months, resulting in a very small total variance in the denominator of $\mathrm{R}^2$.
Consequently, even modest prediction errors can produce highly negative $\mathrm{R}^2$ values for TimeXer and thus unusually large differences between the two models.


\subsection{Global Validation}
\begin{figure*}[t]
    \centering
    \begin{subfigure}[t]{0.49\textwidth}
        \centering
        \includegraphics[width=\linewidth]
        {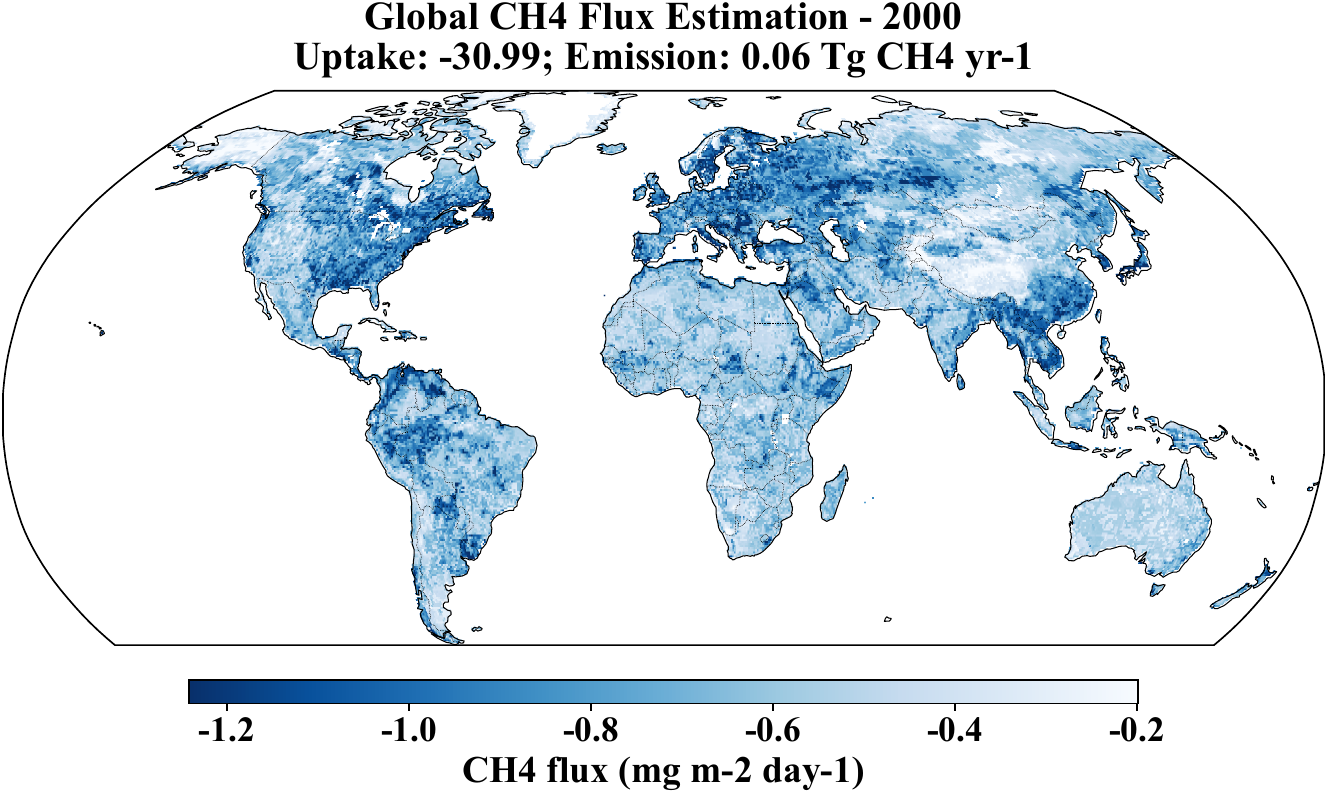}
        \caption{Global methane flux estimated for 2000.}
    \end{subfigure}
    \hfill
    \begin{subfigure}[t]{0.49\textwidth}
        \centering
        \includegraphics[width=\linewidth]
        {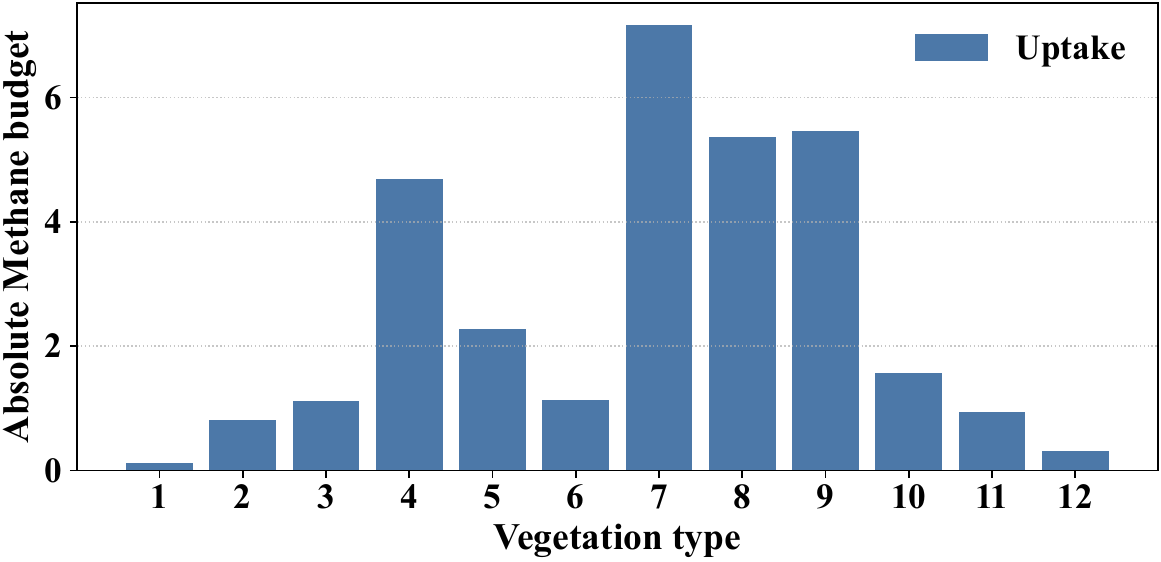}
        \caption{Global uptake budget by vegetation type.}
    \end{subfigure}

    \caption{Global methane flux distribution and uptake budget estimated by \model for 2000.}
    \label{fig:global_patterns}
\end{figure*}

After evaluating \model at chamber sites, we apply it globally to examine regional spatial patterns and estimate the global methane budget. Figure~\ref{fig:global_patterns} presents the resulting global methane flux map and the uptake budget disaggregated by vegetation type for 2000.

Figure~\ref{fig:global_patterns} (a) presents the direct global extrapolation produced by \model for 2000 using environmental inputs at a spatial resolution of $0.5^\circ$.
We apply neither an aridity mask nor a wetland mask after inference, the map therefore reflects the model's unadjusted predictions rather than a product refined through land-cover-based post-processing.
Nevertheless, the predicted distribution reproduces broad and ecologically plausible contrasts in terrestrial methane flux.
Regions containing extensive wetlands, including parts of the Amazon Basin and Southeast Asia, generally exhibit weaker uptake or limited positive fluxes, whereas many well-drained upland regions in Africa and central Europe show stronger methane uptake.

Separately integrating grid cells predicted as methane sinks and sources yields a global soil methane uptake of $30.99~\mathrm{Tg\,CH_4\,yr^{-1}}$ and a small positive emission component of $0.06~\mathrm{Tg\,CH_4\,yr^{-1}}$.
The estimated uptake is consistent with previous global estimates, which generally place the soil methane sink of $20$--$40~\mathrm{Tg\,CH_4\,yr^{-1}}$~\cite{memo2,tem,methane3}.
These results indicate that \model can produce spatially coherent global estimates directly from the gridded inputs.

Figure~\ref{fig:global_patterns} (b) further decomposes the estimated uptake budget by vegetation type.
Grasslands contribute the largest uptake magnitude, followed by tropical forests, xeric shrublands, and boreal forests.
Because the total budget of each vegetation type depends on both its spatial extent and its predicted uptake intensity, this ranking should not be interpreted as a direct comparison of their intrinsic uptake rates.
Nevertheless, the substantial grassland contribution is ecologically plausible because methane oxidation is generally favored in well-aerated, non-waterlogged soils, where atmospheric methane and oxygen can diffuse into the soil.

Together, these results demonstrate the global extrapolation capability of \model at the resolution of the available inputs.
Future studies could incorporate higher-resolution environmental drivers and independent aridity and wetland masks to refine the spatial distribution and global aggregation.

\paragraph{Global Budget Comparison}
\label{app:global_budget}

To further assess the plausibility of our global extrapolation,
we compare the estimated global methane uptake budget in 2000
with two process-based model products, TEM and MeMo.

\begin{table}[t]
    \centering
    \caption{Comparison of global methane uptake budgets in 2000.}
    \label{tab:global_budget}
    \begin{tabular}{lcc}
        \toprule
        Product & Uptake (Tg CH$_4$/yr) & Native Res. \\
        \midrule
        BRIDGE-CH4 & 30.99 & $0.5^\circ$ \\
        TEM        & 23.61 & $0.5^\circ$ \\
        MeMo       & 33.80 & $1.0^\circ$ \\
        \bottomrule
    \end{tabular}
\end{table}

As shown in Table~\ref{tab:global_budget}, our estimate lies between those of TEM and MeMo, and all three fall within the published budget range.
Our estimate of 30.99 Tg CH$_4$/yr is also close to these decadal references~\cite{saunois2025global,memo2,tem,methane3}.
Although such agreement does not constitute independent validation, it provides complementary support for the magnitude of our global estimate.

\paragraph{Leave-One-Region-Out Evaluation}
\label{app:regional_generalization}

To further evaluate the spatial generalization capability of our model beyond random spatial splits, we conduct a leave-one-region-out evaluation against TimeXer, the strongest spatial baseline.
We hold out each region for testing while training on the remaining regions and report the average results over five random seeds.

\begin{table}[t]
    \centering
    \caption{Leave-one-region-out evaluation.}
    \label{tab:regional_generalization}
    \begin{tabular}{lcccc}
        \toprule
        \multirow{2}{*}{Region}
        & \multicolumn{2}{c}{BRIDGE-CH4}
        & \multicolumn{2}{c}{TimeXer} \\
        \cmidrule(lr){2-3} \cmidrule(lr){4-5}
        & RMSE & $R^2$ & RMSE & $R^2$ \\
        \midrule
        North America & \textbf{2.07} & \textbf{0.09}  & 2.16 & -0.01 \\
        Asia          & \textbf{1.23} & \textbf{-0.03} & 1.32 & -0.19 \\
        Oceania       & \textbf{0.93} & \textbf{-0.04} & 0.97 & -0.08 \\
        Europe        & \textbf{2.01} & \textbf{-0.16} & 2.10 & -0.38 \\
        South America & \textbf{0.67} & \textbf{-0.08} & 0.79 & -0.24 \\
        Africa        & \textbf{0.42} & \textbf{-0.14} & 0.44 & -0.15 \\
        \bottomrule
    \end{tabular}
\end{table}

As shown in Table~\ref{tab:regional_generalization}, the low $R^2$ values reflect the difficulty of generalizing across regions.
Sparse chamber coverage limits the representative patterns that the model can learn, while the coarse resolution and substantial bias of TEM lead to large discrepancies from local observations in unseen regions.
Nevertheless, BRIDGE-CH4 consistently outperforms TimeXer across all six regions on both evaluation metrics.
These improvements are consistent with the motivation of our chamber propagation mechanism, which distributes observation-informed representations across the latent grid.
We expect broader chamber coverage to further improve regional generalization.

\paragraph{Partial Dependence across All Features.}
\label{app:pdp}
\begin{figure*}[t]
    \centering
    \includegraphics[width=0.9\textwidth]{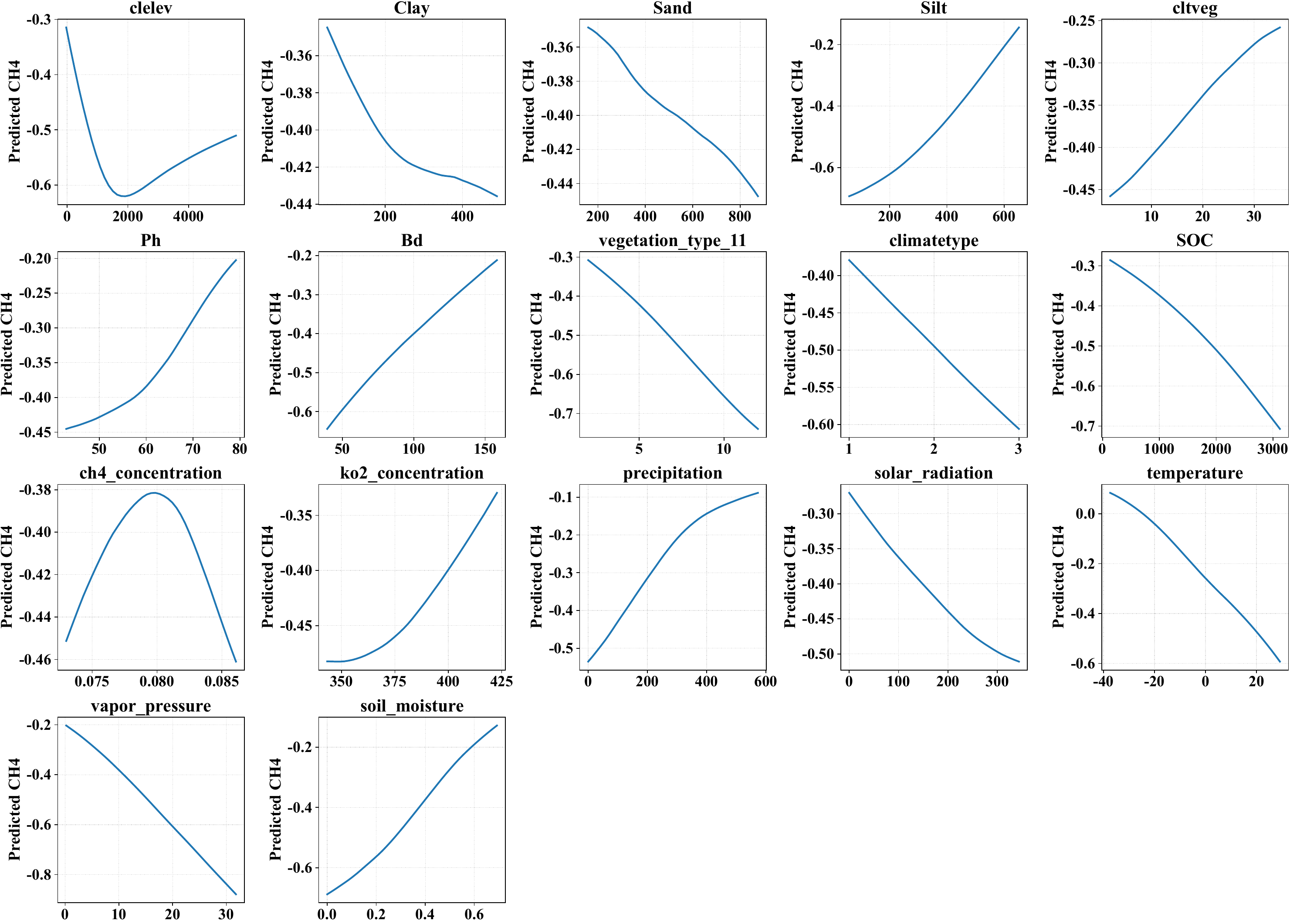}
    \caption{Partial dependence plots for all input features.}
    \label{fig:pdp_all}
\end{figure*}

Figure~\ref{fig:pdp_all} presents the partial dependence plots for all features used in \model.
Elevation (\texttt{clelev}) exhibits a non-monotonic response, with the strongest predicted uptake occurring at intermediate elevations.
Among the soil-texture variables, increasing clay and sand fractions is associated with more negative methane flux, whereas increasing silt content is associated with weaker uptake.
Higher bulk density (\texttt{Bd}) also produces less negative predictions, consistent with reduced pore space and restricted gas transport in compacted soils.
In contrast, higher soil organic carbon (SOC) is associated with stronger predicted uptake, while the learned response to soil pH indicates weaker uptake toward the upper end of its observed range.

The climate-related features further emphasize the importance of hydrothermal conditions.
Increasing precipitation produces a response similar to increasing soil moisture, with progressively less negative fluxes indicating reduced uptake under wetter conditions.
Conversely, increasing solar radiation and vapor pressure is associated with stronger predicted uptake, potentially reflecting their covariation with temperature and surface drying.
Temperature exhibits the most pronounced response among these climate drivers, consistent with the strong temperature sensitivity observed in the main-text analysis.
The atmospheric $\mathrm{CH_4}$ concentration produces a comparatively weak and non-monotonic response, whereas increasing annual $\mathrm{CO_2}$ concentration is associated with less negative methane flux.
Finally, the vegetation-type, sub-vegetation-type (\texttt{cltveg}), and climate-type variables produce different predicted uptake levels across their encoded classes, suggesting that ecosystem characteristics contribute to the spatial heterogeneity of methane uptake.
Because these variables are categorical, their numerical codes do not represent continuous ecological gradients and should not be interpreted as monotonic relationships.
Taken all PDPs together, these results show that \model learns responses consistent with established understanding of natural methane oxidation~\cite{pdp_prove}, supporting its generalizability and scientifically consistent extrapolation.